\documentclass[10pt,twocolumn,letterpaper]{article}

\usepackage[T1]{fontenc}
\usepackage[pagenumbers]{cvpr}

\usepackage{multirow}
\usepackage{microtype}
\newcommand{\method}{ColorMF\xspace}
\newcommand{\dE}{$\Delta E_{00}$\xspace}
\newcommand{\Lum}{\mathbf{L}}
\newcommand{\ab}{\mathbf{c}}

\usepackage{tikz}
\usetikzlibrary{positioning,arrows.meta,fit,calc}

\newcommand{\LDfid}{4.98\xspace}        %
\newcommand{\LDgap}{0.08\xspace}        %
\newcommand{\LDclip}{5.76\xspace}       %
\newcommand{\LDlpips}{0.142\xspace}
\newcommand{\LDdE}{10.57\xspace}
\newcommand{\LDcf}{30.5\xspace}
\newcommand{\LDdiv}{0.090\xspace}
\newcommand{\BDstar}{B+D$^\star$\xspace}

\definecolor{cvprblue}{rgb}{0.21,0.49,0.74}
\usepackage[pagebackref,breaklinks,colorlinks,allcolors=cvprblue]{hyperref}

\title{One Step, Many Colors: Pixel Mean Flows for Diverse Image Colorization}

\author{Adel Zakirov\\
Independent researcher\\
{\small Code and models: \url{https://github.com/AdelZakirov/ColorMF}}}

\begin{document}
\maketitle
\begin{abstract}
A gray image admits many plausible colorings, yet the strongest fast colorizers are deterministic
regressors, and colorizers that sample need tens of network evaluations or a large text-to-image
prior.
\method is a conditional pixel mean-flow model: a transformer trained from scratch that maps a
luminance image and noise to chrominance in one forward pass.
On ImageNet, with a frozen DINOv3 input, the base model samples a colorization in 2.5\,ms and is
level with DDColor in CLIP features (FD 6.09 \vs 6.15) and 0.42 behind in Inception FID (5.32 \vs
4.90), while its samples differ from each other; the large model is ahead in CLIP features
(\LDclip) and \LDgap behind in FID at 7.8\,ms.
The diffusion colorizers we run in the same pipeline take two to three orders of magnitude longer.
In a blind study, 358 participants preferred the post-trained base model to DDColor in 55\% of
3867 pairs ($p=0.004$). On genuine black-and-white photographs DDColor leaves 40\% of the images
essentially gray, and our model colorizes all but 0.15\%.
We report four findings from controlled experiments.
(i)~One step matches, in FID, integrating the learned flow to convergence, and more steps do not
help.
(ii)~Guidance should contrast with a partially masked luminance through a projected direction;
against an empty image it lowers FID only by over- or desaturating colors.
(iii)~Without pretrained features, FID improves with every model size from 4M to 410M parameters,
and a frozen self-supervised encoder lowers it by 1.4 at fixed size.
(iv)~Diversity can be traded for accuracy at inference and by post-training; about half of the
difference between two samples is a global tint, partly set by the low frequencies of the noise.
\end{abstract}

\section{Introduction}
\label{sec:intro}

\begin{figure*}[t]
  \centering
  \includegraphics[width=\linewidth]{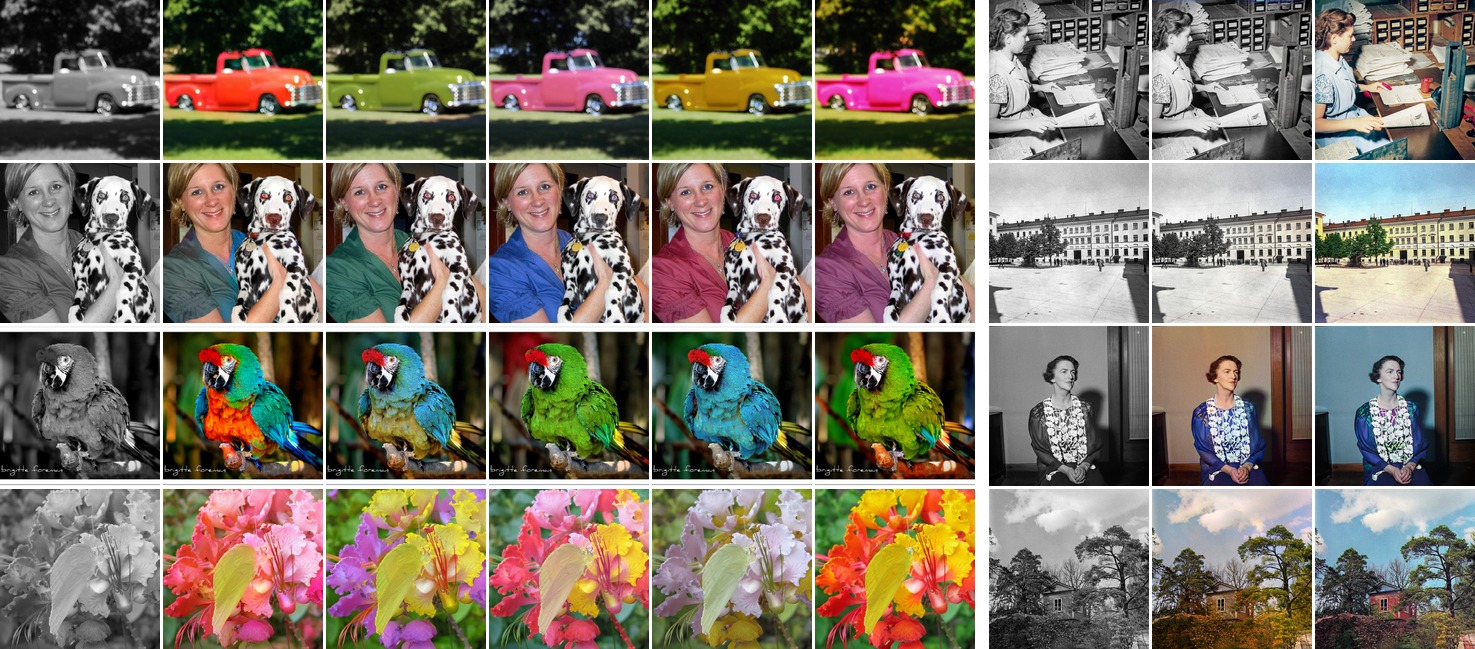}
  \makebox[\linewidth]{\scriptsize
    \makebox[0.1105\linewidth]{Input}\makebox[0.1105\linewidth]{DDColor~\cite{kang2023ddcolor}}%
    \makebox[0.1105\linewidth]{Ours, \#1}\makebox[0.1105\linewidth]{Ours, \#2}%
    \makebox[0.1105\linewidth]{Ours, \#3}\makebox[0.1105\linewidth]{Ground truth}%
    \hspace{0.0075\linewidth}%
    \makebox[0.1105\linewidth]{Input}\makebox[0.1105\linewidth]{DDColor~\cite{kang2023ddcolor}}%
    \makebox[0.1085\linewidth]{Ours}}
  \caption{\textbf{One forward pass, several plausible colorizations} (selected examples).
    Left: ImageNet validation images, three noise seeds of \method-B+D ($\omega=2$), picked among
    173 images whose samples differ strongly and locally (rule in \cref{sec:supp:gallery}).
    Right: genuine black-and-white press photographs (Finna-JOKA, 1940 and earlier), for which no
    ground truth exists; \method-\BDstar, one sample (\cref{sec:exp:compare}). DDColor leaves the
    first two gray, as it does 40\% of this set. An unselected ImageNet grid is in
    \cref{fig:supp:random}.}
  \label{fig:teaser}
\end{figure*}

\begin{figure}[t]
  \centering
  \includegraphics[width=\linewidth]{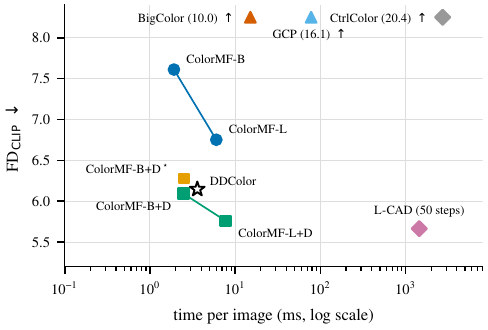}
  \caption{\textbf{Quality against cost} on ImageNet val5k: Fr\'echet distance in CLIP
    features, which no part of our pipeline optimizes, against time per image (one RTX 4090). DDColor is deterministic, all others sample. Diffusion colorizers take 580--1090 times
    longer than \method-B+D.}
  \label{fig:cost}
\end{figure}

A gray image does not determine its colors: a car can be red or blue, a wall white or ochre.
Colorization is therefore a conditional \emph{generation} problem, and a good colorizer should be
able to give several plausible answers~\cite{zhang2016colorful,saharia2022palette}.
The strongest fast colorizers, DDColor~\cite{kang2023ddcolor} and its
predecessors~\cite{ji2022colorformer,weng2022ct2}, regress a single colorization
from the features of a large pretrained backbone; earlier one-pass colorizers that sample through a
VAE~\cite{deshpande2017diverse,messaoud2018structural} or a GAN latent~\cite{wu2021gcp,kim2022bigcolor}
trail them in quality.
Generative colorizers based on diffusion~\cite{saharia2022palette,chang2023lcad} or
autoregressive transformers~\cite{kumar2021coltran,huang2022unicolor} capture the ambiguity but
need tens to hundreds of network evaluations per image, and recent ones build on large
text-to-image models~\cite{seada2025,ctrlcolor2025}.

One-step generators have recently become competitive in class-conditional
generation~\cite{geng2025meanflow,frans2025shortcut,imf2026}, and Pixel MeanFlow
(pMF)~\cite{pmf2026} trains such a generator from scratch directly in pixel space, without an
autoencoder or a teacher.
Applied to colorization, it would give a generative model at the cost of a regressor, because the
condition is an image on the pixel grid of the output and sampling is one pass.
It is not clear in advance that the recipe transfers.
The condition is a dense image rather than a label, guidance has to sharpen colors without pushing
them out of distribution, and the model must learn the semantics that DDColor takes from
ImageNet-22k pretraining.

We study this transfer with \method, a conditional pixel mean-flow model that predicts the
chrominance of a CIELAB image from its lightness and a noise sample (\cref{fig:teaser}).
Its generator is randomly initialized; as in pMF, pretrained networks (VGG, ConvNeXt) enter only
through perceptual training losses, and removing them costs 0.3 FID on a small model and leaves
LPIPS and \dE unchanged.

\textbf{Results.}
With a frozen DINOv3 input~\cite{simeoni2025dinov3}, \method-B+D is level with DDColor in CLIP
features and 0.42 behind in Inception FID at 0.7 of its inference time, and gives a different
colorization per noise seed (\cref{fig:cost}, \cref{sec:exp:compare}); the larger \method-L+D
is ahead of DDColor in CLIP features and \LDgap behind in FID at twice its time.
Among the colorizers that sample, \method has the best FID at comparable diversity.
People prefer a post-trained variant to DDColor (55\% of pairs), and the models carry over
zero-shot to COCO-Stuff, to historical color photographs and to genuine black-and-white
photographs, where DDColor returns a gray image for 40\% of the inputs.

\textbf{Findings.}
Most components come from one-step generation; controlled experiments show what colorization
changes:
\begin{itemize}[nosep,leftmargin=*]
  \item A single step matches, in FID, integrating the learned flow to convergence, and few-step
    sampling does not help, unlike in
    class-conditional generation. A deterministic regressor with the same network is no worse
    in FID; sampling adds diversity and saturation at the same cost (\cref{sec:exp:sampling}).
  \item Guidance with an empty condition,
    the default for labels, lowers FID only by over- or desaturating colors. A weak branch that
    sees the luminance with a random subset of patches hidden, with the guidance direction
    projected, keeps the colorfulness near its unguided value and tolerates a larger guidance
    scale; folded into training, it keeps inference at one pass (\cref{sec:exp:cfg}).
  \item Without pretrained features FID improves with each larger generator we train, and a
    frozen DINOv3 input lowers it by 1.4 at fixed size. With that input a larger generator alone
    does not lower FID further; scaling generator and encoder together does
    (\cref{sec:exp:scaling}).
  \item Diversity can be traded for accuracy through the
    guidance scale, a latent verifier over $k$ samples, Fr\'echet-distance
    post-training~\cite{yang2026fdloss} and distilled autoguidance. About half of the difference
    between two samples is a global tint, partly set by the low frequencies of the noise
    (\cref{sec:exp:dial}).
\end{itemize}

\section{Related work}
\label{sec:related}

\paragraph{Automatic colorization.}
Early learning-based methods regress or classify chrominance per
pixel~\cite{zhang2016colorful,iizuka2016let,larsson2016learning}; Zhang
\etal~\cite{zhang2016colorful} classify over quantized $ab$ bins with class rebalancing to counter
the desaturated conditional mean.
Later work added instance reasoning~\cite{su2020instance}, generative color
priors~\cite{wu2021gcp,kim2022bigcolor} and transformers with color
tokens~\cite{weng2022ct2,ji2022colorformer}.
DDColor~\cite{kang2023ddcolor} decodes multi-scale features of a pretrained ConvNeXt with learned
color queries and is the most widely used reference on ImageNet; MultiColor~\cite{multicolor2024}
reports a lower FID on the same benchmark by combining several color spaces (no public code).
These give one output per input (GAN priors can vary it through the latent code).
Stochastic colorizers sample from VAEs~\cite{deshpande2017diverse,messaoud2018structural},
autoregressive models~\cite{royer2017probabilistic,guadarrama2017pixcolor,kumar2021coltran,huang2022unicolor},
normalizing flows~\cite{caflow2021} or diffusion
models~\cite{saharia2022palette,chang2023lcad}; Palette~\cite{saharia2022palette} already noted
that FID can hide differences in diversity.
Recent methods fine-tune large text-to-image models~\cite{beyondluminance2026}; the closest to
ours in cost, SinColor~\cite{sincolor2026} and Color-Turbo~\cite{colorturbo2025}, reach one step
by building on pretrained latent diffusion, and neither has released its implementation.
\method instead trains a pixel-space one-step generator from scratch.

\paragraph{One-step generative models.}
Flow matching~\cite{lipman2023flow,liu2023rectified} regresses the velocity of a path from noise to
data and samples by integrating it.
Consistency models~\cite{song2023consistency} and shortcut models~\cite{frans2025shortcut} learn
to jump along the trajectory.
MeanFlow~\cite{geng2025meanflow} learns the \emph{average} velocity over an interval through a
differential identity, giving one-step generation without distillation; improved
variants~\cite{imf2026} add guidance as an input and refine the parameterization.
Pixel MeanFlow~\cite{pmf2026} applies the idea in pixel space with an $x$-prediction
transformer~\cite{li2025jit} and perceptual losses.
De Bortoli \etal~\cite{debortoli2025distributional} train diffusion models with the energy
score~\cite{gneiting2007scoring}, and Yang \etal~\cite{yang2026fdloss} fine-tune one-step
generators on a Fr\'echet distance; we use the latter to trade diversity for accuracy.
Sampling several candidates and keeping the best under a verifier is a simple form of
inference-time scaling~\cite{ma2025inferencescaling}; latent verifiers score them from the hidden
states of a one-step generator~\cite{bucciarelli2026latentverifier}, and we train such a head for
colorization.

\paragraph{Guidance.}
Classifier-free guidance (CFG)~\cite{ho2022cfg} extrapolates from an unconditional to a
conditional prediction.
Restricting it to an interval of noise levels~\cite{kynkaanniemi2024interval}, projecting out the
component parallel to the prediction~\cite{sadat2025apg}, or guiding with a weaker
model~\cite{karras2024autoguidance} reduce its side effects.
MeanFlow-type models fold guidance into the training target and take the guidance scale as an
input~\cite{geng2025meanflow,imf2026,pmf2026}.
Han \etal~\cite{degradedcond_guidance} replace the empty condition by a semantically degraded
one in text-to-image models; we show that for colorization the weak branch must remain
partially conditioned and fold this into one-step training.

\section{Method}
\label{sec:method}

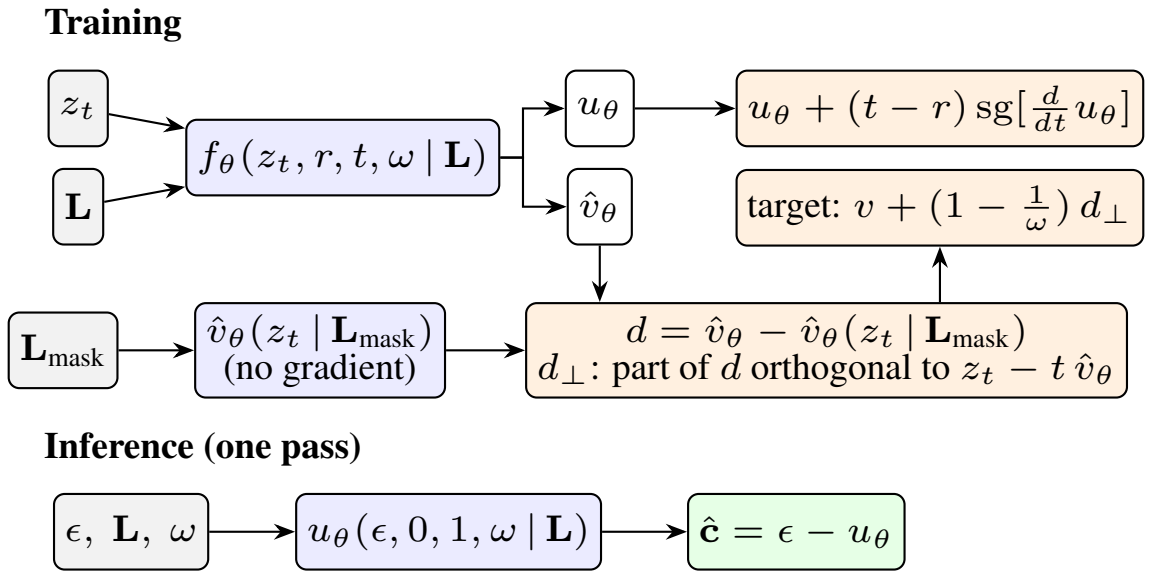
\begin{figure}[t]
  \centering
  \begin{tikzpicture}[
      font=\scriptsize, >={Stealth[length=4pt]},
      box/.style={draw, rounded corners=2pt, minimum height=5mm, inner sep=2pt, align=center},
      net/.style={box, fill=blue!8},
      dat/.style={box, fill=gray!10},
      tgt/.style={box, fill=orange!12}]
    \node[font=\scriptsize\bfseries, anchor=west] at (-0.35,0.55) {Training};
    \node[dat] (zt) at (0,0) {$z_t$};
    \node[dat] (L) at (0,-0.65) {$\Lum$};
    \node[net] (f1) at (1.75,-0.325) {$f_\theta(z_t,r,t,\omega\,|\,\Lum)$};
    \node[box] (u) at (3.45,0) {$u_\theta$};
    \node[box] (v) at (3.45,-0.65) {$\hat v_\theta$};
    \node[tgt] (V) at (5.7,0) {$u_\theta+(t-r)\,\mathrm{sg}[\tfrac{d}{dt}u_\theta]$};
    \node[tgt, anchor=north] (T) at (5.7,-0.4) {target: $v+(1-\tfrac{1}{\omega})\,d_\perp$};
    \node[dat] (Lm) at (-0.1,-1.6) {$\Lum_{\text{mask}}$};
    \node[net] (f2) at (1.6,-1.6) {$\hat v_\theta(z_t\,|\,\Lum_{\text{mask}})$\\[-1pt]{\scriptsize(no gradient)}};
    \node[tgt] (d) at (4.95,-1.6) {$d=\hat v_\theta-\hat v_\theta(z_t\,|\,\Lum_{\text{mask}})$\\[-1pt]$d_\perp$: part of $d$ orthogonal to $z_t-t\,\hat v_\theta$};
    \draw[->] (zt) -- (f1); \draw[->] (L) -- (f1); \draw[->] (Lm) -- (f2);
    \draw[->] (f1.east) -- ++(1.5mm,0) |- (u); \draw[->] (f1.east) -- ++(1.5mm,0) |- (v);
    \draw[->] (u) -- (V);
    \draw[->] (v) -- (v |- d.north);
    \draw[->] (f2) -- (d);
    \draw[->] (T.south |- d.north) -- (T.south);
    \node[font=\scriptsize\bfseries, anchor=west] at (-0.35,-2.25) {Inference (one pass)};
    \node[dat] (in) at (0.35,-2.8) {$\epsilon,\ \Lum,\ \omega$};
    \node[net] (f3) at (2.45,-2.8) {$u_\theta(\epsilon,0,1,\omega\,|\,\Lum)$};
    \node[box, fill=green!10] (out) at (4.75,-2.8) {$\hat\ab=\epsilon-u_\theta$};
    \draw[->] (in) -- (f3); \draw[->] (f3) -- (out);
  \end{tikzpicture}
  \caption{\textbf{\method.} Training: a mean-flow target with guidance folded in; the weak
    branch sees the luminance with a random subset of patches replaced by a null token.
    Inference: one evaluation, with the guidance scale $\omega$ as an input.
    In the +D variant a frozen DINOv3 encodes $\Lum$ (masked alike).}
  \label{fig:method}
\end{figure}

We work in CIELAB.
Given the lightness $\Lum\in[-1,1]^{1\times H\times W}$ of an image, \method samples its
chrominance $\ab\in[-1,1]^{2\times H\times W}$ (the normalized $a^*b^*$ channels) in one network
evaluation (\cref{fig:method}).
We compose the output with the input $\Lum$, so the luminance does not change.

\subsection{Conditional pixel mean flows}
\label{sec:method:mf}

\paragraph{Mean flows.}
We use the linear path of flow matching~\cite{lipman2023flow,liu2023rectified},
$z_t=(1-t)\,\ab+t\,\epsilon$, $t\in[0,1]$, with
$\epsilon\sim\mathcal N(0,\sigma^2 I)$ and $\sigma=0.25$; its velocity is $v=\epsilon-\ab$.
MeanFlow~\cite{geng2025meanflow} models the \emph{average} velocity over an interval,
\begin{equation}
  u(z_t,r,t)=\frac{1}{t-r}\int_r^t v(z_\tau,\tau)\,d\tau ,
\end{equation}
which satisfies $u = v-(t-r)\,\tfrac{d}{dt}u$.
A network $u_\theta(z_t,r,t\,|\,\Lum)$ is trained so that the compound velocity
$V_\theta=u_\theta+(t-r)\,\mathrm{sg}\!\left[\tfrac{d}{dt}u_\theta\right]$ matches $v$, where
$\mathrm{sg}$ stops gradients and the total derivative
$\tfrac{d}{dt}u_\theta=\hat v_\theta\,\partial_z u_\theta+\partial_t u_\theta$ is one
Jacobian--vector product.
Following improved mean flows~\cite{imf2026,pmf2026}, the tangent $\hat v_\theta$ is the
network's own prediction of the instantaneous velocity, given by an auxiliary head that regresses
the guided target $v_\omega$ of \cref{sec:method:cfg} ($v$ without guidance).
Each loss term $\ell$ is normalized adaptively as $\ell/\mathrm{sg}(\ell+0.01)$, and $(r,t)$ are
drawn from a logit-normal distribution with $r=t$ for half of the batch, as in
pMF~\cite{pmf2026}.
Since $z_1=\epsilon$, sampling is a single evaluation,
\begin{equation}
  \hat\ab=\epsilon-u_\theta(\epsilon,0,1,\omega\,|\,\Lum),\qquad \epsilon\sim\mathcal N(0,\sigma^2 I),
  \label{eq:sample}
\end{equation}
where $\omega$ is the guidance scale of \cref{sec:method:cfg}, an input of the network.

\paragraph{Network.}
We follow the pMF transformer~\cite{pmf2026,li2025jit}: $16\times16$ patches, RoPE, qk-normalized
attention, SwiGLU blocks with zero-initialized residual gates and an $x$-prediction output.
The noisy chrominance $z_t$ and the condition $\Lum$ are embedded by separate patch embedders and
summed; the $\Lum$ tokens are also re-injected into every block through zero-initialized
gates, so the condition reaches all depths at full resolution.
Four prefix tokens carry the summed embeddings of $t-r$, of the guidance scale and of the guidance
interval (\cref{sec:method:cfg}).
A shared trunk feeds two heads of equal depth: the $u$-head used at inference and the
auxiliary $v$-head, which gives the tangent and is dropped after training (118M of the 175M
parameters of the B model remain).
We train four sizes from Tiny (4M inference parameters) to L (410M; \cref{tab:supp:sizes}).

\paragraph{Losses.}
Besides the mean-flow and velocity losses, pMF applies perceptual losses to the clean prediction
at $t<0.8$; we keep LPIPS-VGG~\cite{zhang2018lpips} (weight 0.4) and a ConvNeXt-V2~\cite{woo2023convnextv2}
feature loss (0.1) on random crops.
For colorization we add a \emph{chroma-edge loss}: an L1 distance between soft Sobel edge maps
$|\nabla\ab|/(|\nabla\ab|+\tau)$ of the prediction and the target, up-weighted on target edges.
It penalizes color bleeding across object boundaries, which neither pixel nor perceptual losses
target, and is the largest gain among our changes to the losses ($-0.86$ FID in a
10-epoch continuation; ablation and settings in \cref{tab:recipe,tab:supp:hparams}).
Perceptual and edge losses act on the clean prediction $z_t-t\,u_\theta$.

\subsection{Masked-condition guidance folded into training}
\label{sec:method:cfg}

Classifier-free guidance~\cite{ho2022cfg} contrasts a conditional prediction with a weakly
conditioned one.
MeanFlow models fold it into the target: with probability $p$ the condition is dropped, and
otherwise the network regresses
$v+(1-\tfrac1\omega)\,(\hat v_\theta^{\text{cond}}-\hat v_\theta^{\text{weak}})$ with the guidance scale
$\omega$ as an input~\cite{geng2025meanflow,imf2026}.
At inference one pass then produces the guided field.

\paragraph{The weak condition.}
For a class label the natural weak condition is ``no label''.
For colorization, removing the luminance changes the task.
Without $\Lum$ the model can only paint a generic image, so the difference between the two
predictions is about as large as the prediction itself, and extrapolating
along it pushes colors out of distribution unless guidance is restricted to an interval of noise
levels (\cref{sec:exp:cfg}).
We instead hide a random fraction $\rho\sim\mathcal U(0.25,0.75)$ of the $16\times16$ luminance
patches, replacing their tokens by a learned null token.
The weak branch still sees part of the structure; the difference is about half as large and
points to where the hidden context refines the color.

\paragraph{Training target.}
A fraction $p=0.1$ of the examples, restricted to the $r=t$ rows as in pMF, are trained under a
masked luminance and learn the weak velocity field.
For the remaining examples we compute
$d=\hat v_\theta(z_t\,|\,\Lum,\omega)-\hat v_\theta(z_t\,|\,\Lum_{\text{mask}},1)$ with a fresh mask
and no gradient, where the network's velocity prediction $\hat v_\theta$ is taken at the sampled
$\omega$ for the full condition and at $\omega=1$ for the masked one (the self-consistent target of
pMF~\cite{pmf2026}), keep only its component $d_\perp$ orthogonal to the conditional clean prediction
$z_t-t\,\hat v_\theta$, as in APG~\cite{sadat2025apg} with $\eta=0$, and regress
\begin{equation}
  v_\omega = v+\Bigl(1-\frac1\omega\Bigr)\,d_\perp,
  \qquad \log\omega\sim\mathcal U(0,\log 8),
\end{equation}
applied only inside a sampled guidance interval $[t_{\min},t_{\max}]$ that is also an
input~\cite{kynkaanniemi2024interval,pmf2026}.
At inference $\omega$ is an input and sampling remains \cref{eq:sample}; we use $\omega=2$ and the
full interval $[0,1]$ unless stated otherwise.

\subsection{Optional semantic input}
\label{sec:method:semantic}

DDColor and most strong colorizers rely on pretrained recognition features.
To measure what such features add, a variant (+D) feeds the gray image to a frozen
DINOv3 ViT-B/16~\cite{simeoni2025dinov3}.
Its patch tokens, on the same $16\times16$ grid, pass through RMSNorm and a zero-initialized
linear layer and are added to the $\Lum$ tokens (0.6M new parameters).
The encoder runs once per image and is shared by all samples.
During guidance training the same patch mask hides the corresponding encoder \emph{input}
patches, so that the hidden content cannot reach the weak branch through the encoder's global
attention, as it could if only its output tokens were masked.
We call the variants without and with this input \method-B and \method-B+D, and similarly for
other sizes.

\subsection{A dial for stochasticity}
\label{sec:method:inference}

Besides the guidance scale, we use four inexpensive ways to trade diversity for fidelity or
saturation.

\paragraph{Latent verifier.}
Following latent verifiers for one-step generators~\cite{bucciarelli2026latentverifier}, a small
head (attention pooling and an MLP, 0.3M parameters) reads the generator's trunk tokens of each
candidate and predicts its LPIPS to the ground truth.
It is trained with a listwise loss: for $k$ candidates of one image, the cross-entropy between
$\mathrm{softmax}(-s)$ of the predicted scores and $\mathrm{softmax}(-\mathrm{LPIPS}/T)$ with
$T=0.01$.
At inference we draw $k$ samples and keep the lowest score; the head costs less than 1\% of a
generator pass (training and cost in \cref{sec:supp:select}).

\paragraph{Fr\'echet-distance post-training.}
FD-Loss~\cite{yang2026fdloss} fine-tunes a one-step generator to minimize the Fr\'echet distance
between Inception features~\cite{szegedy2016inception} (the pytorch-fid network) of its samples and of the training set,
with generated statistics tracked by an exponential moving average.
For colorization it removes most of the sample-to-sample variation; without the semantic input
the model becomes nearly deterministic, as DDColor is.
Since it optimizes the features used by FID, we also report a distance in CLIP features.

\paragraph{Distilled autoguidance.}
Guiding the model by an early checkpoint of itself~\cite{karras2024autoguidance} restores
saturation but costs a second pass; we distill it into the FD post-trained model with the
guidance weight $w$ as one more input, so it remains a single pass (\cref{tab:supp:saturation}).
We write \method-\BDstar for the B+D model with both FD post-training and distilled autoguidance
at $w=2$.

\paragraph{Low-frequency-free noise.}
At inference we can subtract from $\epsilon$ its $64\times64$ block means, which leaves its
norm almost unchanged; \cref{sec:exp:dial} measures the effect.

\section{Experiments}
\label{sec:exp}

\subsection{Setup}
\label{sec:exp:setup}

\paragraph{Data and evaluation.}
We train on ImageNet-1k~\cite{russakovsky2015imagenet} (center crop, $256^2$, horizontal flips),
using 1.12M of the 1.28M training images after removing grayscale, negative or oddly tinted
images and duplicates, and evaluate on the first 5{,}000 validation images, unfiltered (2.5\% grayscale; without them
DDColor's FID is 5.05 instead of 4.90) and center-cropped (``val5k''; all 50k in
\cref{tab:supp:val50k}).
We report FID~\cite{heusel2017fid} (pytorch-fid Inception), the Fr\'echet distance in CLIP
ViT-L/14 image features~\cite{radford2021clip,stein2023exposing} (FD$_\text{CLIP}$), which no part
of our pipeline optimizes, LPIPS (AlexNet)~\cite{zhang2018lpips} and \dE~\cite{sharma2005ciede2000}
to the ground truth, colorfulness CF~\cite{hasler2003colorfulness} (38.5 for the ground truth) and
\emph{diversity}, the mean LPIPS between two samples of the same input.
FID, LPIPS, \dE and CF are of the first sample.
Absolute FIDs depend on the protocol (the released DDColor checkpoint scores 4.90 on our
crops with pytorch-fid, 3.25 on the same crops with its own FID code and 3.92 in its paper), so we re-run every method
in one pipeline and list published numbers only in \cref{tab:published}.
DDColor runs at input 256, its better setting on these crops (FID 6.62 at its default 512).
Across noise seeds the FID of a model varies by $\sigma\approx0.07$ and FD$_\text{CLIP}$ by
$\approx0.04$; across retrainings of a small model FID varies by $\approx0.3$.
There is no separate validation split: the recipe and $\omega=2$ were fixed on val5k with S models
and an earlier B model. The step of FD post-training of B+D (25k) was chosen on held-out
validation images 5001--15000 (lowest LPIPS, FID within 0.01 of the best step); for B we take the
last step.

\paragraph{Training.}
All models use Muon~\cite{jordan2024muon} with learning rate $10^{-3}$, batch 256, bf16 and 500
epochs with a linear learning-rate decay over the last 50~\cite{hagele2024scaling}, and a
power-function EMA~\cite{karras2024edm2} for evaluation; B trains in 6.5 days on four H200 GPUs.
The recipe was assembled from paired 10-epoch continuations of an earlier B model and from short S
runs (\cref{tab:supp:sweeps}); the chroma-edge loss and the learning-rate decay matter most ($-0.86$ and
$-0.39$ FID).

\subsection{Comparison with other colorizers}
\label{sec:exp:compare}

\begin{table*}[t]
  \caption{\textbf{Colorization on ImageNet val5k ($256^2$)}, all rows with the same crops and
    metric code; first sample, $\omega=2$. Features: pretrained networks used at inference
    ($^\dagger$supervised, ImageNet-22k; $^\ast$frozen, self-supervised). Time: ms per image on
    one RTX 4090 (batch 64, bf16, encoder included; $^\ddagger$other settings, see \cref{tab:supp:cost}).
    Baselines: released weights, automatic mode; GAN priors get a class predicted from the gray
    input. \BDstar: FD post-training and distilled autoguidance, one pass. Last row: best of 8 by
    the latent verifier (8 trunk passes, one $u$-head pass), not ranked.}
  \label{tab:main}
  \centering\small
  \setlength{\tabcolsep}{6pt}
  \begin{tabular}{@{}llccccccc@{}}
    \toprule
    Method & features & ms & FID$\downarrow$ & FD$_\text{CLIP}\downarrow$ & LPIPS$\downarrow$ &
      \dE$\downarrow$ & CF (38.5) & diversity \\
    \midrule
    DDColor~\cite{kang2023ddcolor} & ConvNeXt-L$^\dagger$ & 3.6 & \textbf{4.90} & 6.15 & \textbf{0.134} & \textbf{9.39} & 40.5 & 0 \\
    L-CAD~\cite{chang2023lcad}, 50 steps & fine-tuned LDM & 1450$^\ddagger$ & 6.81 & \textbf{5.66} & 0.170 & 11.14 & 26.5 & 0.136 \\
    CtrlColor~\cite{ctrlcolor2025}, 20 steps & SD\,1.5 & 2720$^\ddagger$ & 16.59 & 20.37 & 0.280 & 16.68 & 67.8 & 0.180 \\
    GCP~\cite{wu2021gcp}, latent shift & BigGAN, BEiT-L & 78$^\ddagger$ & 6.47 & 16.05 & 0.178 & 11.83 & 34.0 & 0.115 \\
    BigColor~\cite{kim2022bigcolor}, $z$ std 3 & BigGAN, BEiT-L & 15$^\ddagger$ & 6.58 & 10.00 & 0.191 & 12.94 & 46.6 & 0.095 \\
    \midrule
    \method-Tiny & -- & 0.1 & 12.20 & 13.82 & 0.208 & 13.18 & 28.3 & 0.179 \\
    \method-S & -- & 0.5 & 8.78 & 9.26 & 0.190 & 12.55 & 30.6 & 0.171 \\
    \method-B & -- & 1.9 & 6.70 & 7.61 & 0.166 & 11.57 & 28.9 & 0.126 \\
    \quad + FD post-training & -- & 1.9 & 5.99 & 6.65 & 0.142 & 9.79 & 27.5 & 0.035 \\
    \method-L & -- & 6.0 & 6.38 & 6.75 & 0.160 & 11.33 & 30.7 & 0.104 \\
    \midrule
    \method-B+D & DINOv3-B$^\ast$ & 2.5 & 5.32 & 6.09 & 0.148 & 10.66 & 29.5 & 0.106 \\
    \quad + FD post-training & DINOv3-B$^\ast$ & 2.5 & 5.10 & 6.28 & 0.138 & 9.87 & 30.1 & 0.074 \\
    \method-\BDstar & DINOv3-B$^\ast$ & 2.5 & 5.14 & 6.28 & 0.149 & 10.30 & 37.0 & 0.088 \\
    \method-L+D & DINOv3-L$^\ast$ & 7.8 & \LDfid & \LDclip & \LDlpips & \LDdE & \LDcf & \LDdiv \\
    \midrule
    B+D, $\omega{=}1.5$, verifier $k{=}8$ & DINOv3-B$^\ast$ & 9.4 & 5.22 & 6.01 & 0.133 & 9.57 & 33.6 & -- \\
    \bottomrule
  \end{tabular}
\end{table*}

\Cref{tab:main} and \cref{fig:cost} compare \method with five released colorizers run in the same
pipeline.
Without any pretrained network at inference, \method-B is 1.8 FID behind DDColor, which uses an
ImageNet-22k backbone. It is level in FID with L-CAD (6.70 \vs 6.81), which needs 100 network
passes per image, but behind it in CLIP features (7.61 \vs 5.66).
CtrlColor oversaturates in automatic mode.
The one-pass GAN-prior colorizers GCP and BigColor are close to \method-B in FID (6.47 and 6.58)
but far behind in CLIP features (16.1 and 10.0): GCP gives regions wrong hues and chroma speckle,
and BigColor oversaturates.

With the frozen DINOv3 input, \method-B+D is level with DDColor in CLIP features (6.09 \vs 6.15)
and 0.42 behind in Inception FID, at a lower cost per pass (108 \vs 133 GFLOPs, DINOv3 included),
and each noise sample gives a different colorization; DDColor keeps better single-sample LPIPS
and \dE.
\method-L+D, at twice DDColor's time, is ahead of it in CLIP features (\LDclip \vs 6.15) and
\LDgap behind in FID (\LDfid \vs 4.90), about the spread between noise seeds.
Among the colorizers that sample, \method-B+D has the lowest FID at every guidance scale (5.68 at
$\omega=1$, where its diversity, 0.126, lies between GCP's and L-CAD's); only L-CAD is ahead in
CLIP features.
In DDColor's FID code B+D is level with it on our crops (3.24 \vs 3.25) but behind in its full
protocol (3.50 \vs 3.34; \cref{tab:supp:ddcolorproto}).
FD post-training, which optimizes Inception statistics, narrows the Inception gap to 0.24 in
\method-\BDstar (5.14).

In a blind two-alternative study (358 volunteers, 300 random validation images, attention checks),
people preferred \method-\BDstar to DDColor in 55.2\% of 3867 comparisons (Owen 95\% interval
52.6--57.8\%; $p=0.004$, bootstrap over people and images) and to CtrlColor in 92\%
(\cref{sec:supp:human}). It wins where it is the less colorful of the two outputs and loses where it is
the more colorful one (60\% \vs 43\% of the pairs, all batches).

\paragraph{Zero-shot.}
On COCO-Stuff DDColor keeps its lead over \method-\BDstar (4.10 \vs 4.29 in its protocol).
On 1818 Prokudin-Gorsky photographs (1905--1915) our one-step models beat it in FID by 1.5--2.4
(paired bootstrap), and DDColor oversaturates (CF 36.7; originals 31.0, \BDstar 31.4).
On 4594 genuine black-and-white photographs up to 1940 (Finna-JOKA, CC BY; \cref{fig:teaser},
right), DDColor returns an essentially gray image for 40\% of them, likely because it learned this
from the black-and-white photographs in the ImageNet training set, which we filter out.
\method-\BDstar colorizes all but 7 (0.15\%), but casts the whole image in a strong global tint for
16\% of them (10\% with the low-frequency-free noise of \cref{sec:exp:dial}); CtrlColor does so
for 41\% while doubling the colorfulness (all in \cref{sec:supp:oldphotos}).

\subsection{One step is enough}
\label{sec:exp:sampling}

\begin{table}[t]
  \caption{\textbf{Sampling.} Top: the B model of FID 8.09 (no guidance, DINOv3 input or perceptual
    losses; with learning-rate decay; seeds 1 and 2), with one or two average-velocity steps and with
    ODEs on the instantaneous velocity ($v$-head) of the same network. Bottom: S trained from
    scratch as a mean flow, as plain flow matching (FM; same network, losses, guidance and
    schedule; ODE on its velocity), both with masked guidance at $\omega=2$, or as a deterministic
    regressor (zero noise, no guidance).}
  \label{tab:sampling}
  \centering\small
  \setlength{\tabcolsep}{2.8pt}
  \begin{tabular}{@{}lrccccc@{}}
    \toprule
    sampler & NFE & FID$\downarrow$ & LPIPS$\downarrow$ & \dE$\downarrow$ & CF & div. \\
    \midrule
    one step (ours) & 1 & 8.09 & 0.171 & 11.75 & 32.2 & 0.146 \\
    $1\to0.7\to0$ & 2 & 8.89 & 0.174 & 11.94 & 31.4 & 0.150 \\
    ODE, Euler & 32 & 8.44 & 0.160 & 10.99 & 28.8 & 0.116 \\
    ODE, Heun & 127 & 8.13 & 0.167 & 11.57 & 31.9 & 0.138 \\
    ODE, Euler & 128 & 8.18 & 0.165 & 11.45 & 31.4 & 0.134 \\
    \midrule
    \multicolumn{7}{@{}l}{\emph{S from scratch:}} \\
    mean flow, one step & 1 & 10.20 & 0.200 & 12.95 & 31.5 & 0.184 \\
    FM, one step & 1 & 10.80 & 0.167 & 10.25 & 17.0 & 0.059 \\
    FM, Heun & 31 & 9.95 & 0.186 & 11.87 & 24.5 & 0.148 \\
    FM, Heun & 127 & 10.04 & 0.195 & 12.45 & 28.2 & 0.172 \\
    regressor & 1 & 9.93 & 0.150 & 9.66 & 27.0 & 0 \\
    \bottomrule
  \end{tabular}
\end{table}

To test whether the single step costs quality, we integrate the instantaneous velocity that the
same network learns (\cref{tab:sampling}).
As the ODE converges (127--128 evaluations) its FID reaches the one-step value, so in FID mean-flow
training compresses the learned flow into one step without loss; coarse ODEs are paler and less
diverse, closer to the conditional mean, and a small LPIPS and \dE advantage of the converged ODE
remains.
Unlike in class-conditional generation~\cite{geng2025meanflow}, more average-velocity steps do not
help: two are \emph{worse} here and, with guidance, within 0.1 FID (\cref{tab:supp:steps}); after the first
jump the state is already averaged, while the network was trained only on interpolations from real
colorizations.
Training for the flow alone matches the single step: plain flow matching with the same network,
losses and schedule is within 0.25 FID of one mean-flow step at equal $\omega\ge1.5$, and paler and
less diverse at every step count (\cref{tab:sampling}, bottom; level at matched colorfulness,
\cref{sec:supp:fm}).

A deterministic regressor with the same network is not behind in set metrics, and the metrics
disagree on the order. Over two training runs it leads by 0.25 in FID (9.86 \vs 10.11) and by 0.76
in FD$_\text{CLIP}$ (9.57 \vs 10.33), and the mean flow leads by 0.64 in DINOv3 features (8.52 \vs
9.16; \cref{sec:supp:regressor}).
The regressor and the FM single step (CF 17) have the best LPIPS and \dE; both metrics favor
averaged colors.
FID does not detect a collapse either: in a 33-epoch S protocol, an energy
score~\cite{gneiting2007scoring,debortoli2025distributional} on two samples lowers FID from 11.49
to 10.07, and without its repulsive term FID is almost the same (10.23) while the model becomes a
near-gray regressor (diversity 0.003, CF 9.8).
At equal cost, sampling adds diversity and color but does not lower FID. We therefore report
colorfulness and diversity throughout, and in the next sections we change the training target
(guidance, semantics, scale) and keep the one-step sampler.

\subsection{Guide against a partially hidden condition}
\label{sec:exp:cfg}

\begin{table}[t]
  \caption{\textbf{Weak condition $\times$ projection for guidance} (S from scratch, 60 epochs
    including the learning-rate decay). Means of two training runs (other initialization and data
    order; empty $\Lum$ without projection: one run). Projection: only the component of the
    guidance direction orthogonal to the conditional clean prediction enters the target
    (\cref{sec:method:cfg}). FD$_\text{C}$: FD$_\text{CLIP}$ at $\omega=2$. Per-run values are in
    \cref{tab:supp:scratchseed}.}
  \label{tab:cfg}
  \centering\small
  \setlength{\tabcolsep}{2.4pt}
  \begin{tabular}{@{}llcccccc@{}}
    \toprule
    & & \multicolumn{2}{c}{FID$\downarrow$} & FD$_\text{C}\!\downarrow$ & \multicolumn{2}{c}{CF (38.5)} & div. \\
    \cmidrule(lr){3-4}\cmidrule(lr){5-5}\cmidrule(lr){6-7}\cmidrule(l){8-8}
    weak cond. & proj. & $\omega{=}2$ & $\omega{=}3$ & $\omega{=}2$ & $\omega{=}2$ & $\omega{=}3$ & $\omega{=}2$ \\
    \midrule
    none & -- & 10.63 & -- & 9.96 & 30.7 & -- & 0.172 \\
    \midrule
    empty $\Lum$ & -- & 12.65 & 17.18 & 11.77 & 44.7 & 52.2 & 0.224 \\
    empty $\Lum$ & \checkmark & 10.31 & 10.86 & 11.20 & 22.1 & 12.8 & 0.143 \\
    masked & -- & 10.38 & 10.83 & 10.55 & 35.1 & 39.5 & 0.195 \\
    masked (ours) & \checkmark & 10.11 & \textbf{10.00} & 10.33 & 30.9 & 26.5 & 0.182 \\
    \bottomrule
  \end{tabular}
\end{table}

An empty luminance defines a different task (\cref{sec:method:cfg}).
Measured on trained models, the difference between the clean predictions with the full and with
the empty luminance is about as large as the prediction itself (0.87--1.24 of its norm on three
models); with a masked luminance it is half as large (0.46--0.64 on four models), and a fifth of
its energy is parallel to the prediction, that is, a change of saturation (\cref{tab:supp:geometry}).

\Cref{tab:cfg} crosses the weak condition with the projection on S trained from scratch.
Without the projection, the empty condition pushes the colors out of distribution (CF 44.7 at
$\omega=2$) and FID above the unguided model; restricted to an interval of noise levels it stays
plausible but brings no gain (\cref{tab:supp:scratch}).
At $\omega=2$ each of the other three variants lowers FID, the combination most, but their
differences (0.2--0.3) are of the order of the spread between runs (up to 0.24).
They differ in color: the projected empty condition pales the samples and removes
diversity (CF 22.1, diversity $-17\%$), and the unprojected mask saturates them (CF 35.1).
At $\omega=3$ Inception FID separates them too: the combination still improves (10.00), while either part
alone is behind the unguided model (10.86 and 10.83), one nearly gray (CF 12.8), the other
oversaturated (CF 39.5) and worse than no guidance in LPIPS and \dE in both runs.
Only the combination keeps colorfulness and diversity near the unguided values.

The gain depends on the feature space and on the model. On S, guidance improves Inception and
DINOv3 features (FD 9.26 to 8.52 at $\omega=2$) but not CLIP features: there the unguided model is
the best, ours follows, the empty-condition variants are a point behind (\cref{tab:cfg}), and
every variant is worse at $\omega=3$ (ours 11.21). In the final models guidance improves CLIP
features for B (7.86 to 7.61) and for B+D, up to $\omega=2$ (6.33, 6.14, 6.09 and 6.11 at
$\omega=1$, 1.5, 2 and 3), but not for L+D (5.72 to 5.76).
The larger the model, the less guidance adds: from $\omega=1$ to 2 FID falls by 0.90, 0.64, 0.25
and 0.11 from Tiny to L, by 0.36 for B+D and by 0.07, the spread between noise seeds, for L+D.
Added to an earlier B model for 10 epochs, masked guidance lowers FID by 1.1 at $\omega=2$, and
by 0.4 with the DINOv3 input, with LPIPS and \dE unchanged (\cref{tab:supp:cfgB,tab:supp:cfgsemantic}).
In the final B, L, B+D and L+D models diversity drops by 10--19\% from $\omega=1$ to 2
(B+D: \cref{fig:dial}).

\subsection{Semantics from scale or from a frozen encoder}
\label{sec:exp:scaling}

\begin{figure*}[t]
  \centering
  \includegraphics[width=\linewidth]{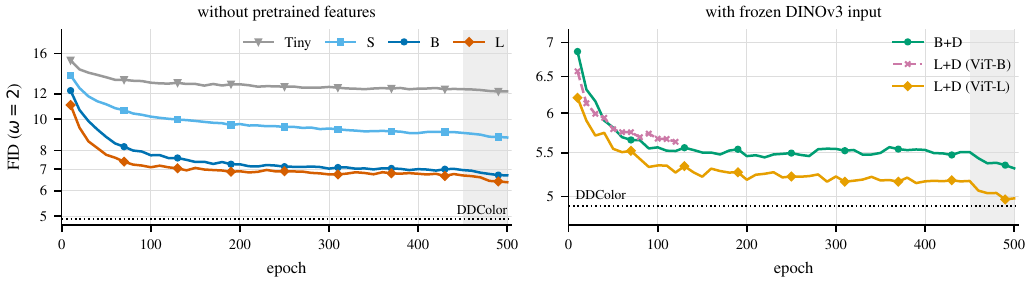}
  \caption{\textbf{Training curves} (val5k FID at $\omega=2$, every 10 epochs, logarithmic axis;
    gray band: learning-rate decay). Left: no pretrained features. Right: frozen DINOv3 input;
    L+D (ViT-B) uses the same ViT-B encoder as B+D and was stopped after it tracked B+D for 120
    epochs; L+D (ViT-L) scales the encoder with the generator.}
  \label{fig:scaling}
\end{figure*}

\Cref{fig:scaling} follows four model sizes trained with the same recipe, one run each.
Without pretrained features, each larger model has a lower FID at every evaluated epoch: at epoch
30, Tiny, S, B and L reach 13.96, 11.78, 9.87 and 8.54, and after 500 epochs
12.20, 8.78, 6.70 and 6.38, with diminishing returns.
The frozen DINOv3 input lowers FID by 1.4 at the B size, but B+D plateaus near 5.5 by epoch 150,
and a 3.5 times larger generator with the same ViT-B encoder stays within 0.3 of it for 120
epochs.
With generator and encoder scaled together (L with ViT-L), FID is below that of B+D at every
evaluated epoch and ends at \LDfid against 5.32.
We cannot say which of the two matters, because we did not train the B generator with the larger
encoder.

\subsection{Stochasticity is a dial}
\label{sec:exp:dial}

\begin{figure}[t]
  \centering
  \includegraphics[width=\linewidth]{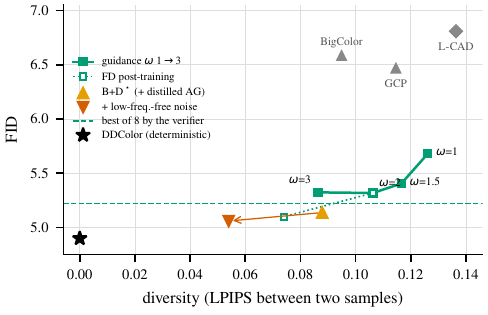}
  \caption{\textbf{One model, several operating points} (\method-B+D, val5k): guidance scale,
    FD post-training, distilled autoguidance (\BDstar), low-frequency-free noise and best-of-8
    selection by the latent verifier (dashed: its diversity across repeated selections is not
    measured). Gray: the other colorizers that sample (CtrlColor, FID 16.6, is off the axis).}
  \label{fig:dial}
\end{figure}

FID is computed on one sample per input and does not measure diversity, so we plot operating
points of B+D against both (\cref{fig:dial}): inference-time settings of one model and
post-trained variants.
Increasing $\omega$ trades diversity for FID up to $\omega=2$; beyond it only diversity drops.
Every operating point has a lower FID than the other colorizers that sample.

\paragraph{Selection.}
Among four samples of B+D at $\omega=1.5$, the one closest to the ground truth has LPIPS 0.114
(closest by \dE: 8.18), below DDColor's 0.134 and 9.39 (curves over $k$ in \cref{fig:supp:bestofk}).
The latent verifier, trained to predict LPIPS, recovers 34--40\% of this gain over a single sample
and at $k=8$
brings the LPIPS of B+D to DDColor's (0.133 \vs 0.134) and its FD$_\text{CLIP}$ below it (6.01
\vs 6.15), but not its \dE (9.57 \vs 9.39).

\paragraph{Post-training.}
FD post-training makes B nearly deterministic (diversity 0.126 to 0.035) while improving FID,
LPIPS and \dE, a gain that also shows in CLIP and DINOv3 features; for B+D the Inception gain does
not carry over to CLIP features (6.09 to 6.28).
Our outputs are less saturated than the ground truth (CF 29.5 \vs 38.5), but the model can
produce more saturated ones: autoguidance distilled into the
post-trained model brings CF to 37.0 in one pass at an unchanged FID, at a cost in LPIPS
($+0.011$) and \dE ($+0.43$).

\paragraph{The noise sets part of the global color.}
Over 8 seeds, a third of the variation of an output's global color (its mean $a^*b^*$) on ImageNet
is between seeds rather than between images, and over half on old photographs; the two channel
means of the noise alone explain 19\% of this seed-to-seed part.
Removing the $64\times64$ block means from the noise (low noise frequencies also matter in
diffusion~\cite{guttenberg2023offsetnoise,wu2024freeinit}) samples at the average low-frequency noise.
For \method-\BDstar it lowers FID from 5.14 to 5.06, LPIPS from 0.150 to 0.141 and \dE from 10.33
to 9.74 (means of two samples), about what the medoid of four samples gives, at the cost of
diversity (0.088 to 0.054).
Shrinking the whole noise instead turns every output gray, and noise correlated with the
luminance saturates it (\cref{sec:supp:oldphotos}).
Global tint is about half of what differs between two samples: of the per-pixel $a^*b^*$ difference,
42\% (B+D) to 48\% (\BDstar) is a shift of the image mean and the rest is local, the same split
as for L-CAD and CtrlColor (42\%). Where samples differ locally, whole objects change color
(\cref{fig:teaser}, left).

\section{Limitations and conclusion}
\label{sec:conclusion}

\paragraph{Limitations.}
We train on one dataset at $256^2$ and
test on three others only zero-shot, one of them without ground truth. There is no separate validation split, so the recipe and the guidance scale
were chosen on the evaluation images, albeit with other models. The training losses include
LPIPS-VGG and ConvNeXt features, the verifier predicts LPIPS and FD post-training optimizes
Inception statistics; we therefore also report CLIP features, \dE, colorfulness and diversity.
Diversity as LPIPS between two samples counts any change, including global tints. A deterministic regressor with the same network is
no worse in FID and far better in LPIPS and \dE; sampling adds diversity and saturation.
The human study covers ImageNet only, with volunteers
rather than paid raters, and its analysis rule was fixed during collection (\cref{sec:supp:human}). The +D models use DINOv3, trained on a large web-scale
corpus, and are not ``from scratch''. The cost we match is inference cost; training is costly (6--16 days on a node with 2--4 GPUs per
model), and the scaling runs are single seeds.

\paragraph{Broader impact.}
Automatic colorization of historical photographs can be mistaken for a record of the actual
colors; outputs should be labeled as reconstructions, and sampling several of them makes this
uncertainty visible. ImageNet contains images of people, and colorizers can inherit biases in skin
and hair color from it; we did not evaluate this.

\paragraph{Conclusion.}
A one-step pixel-space generator is level with a strong deterministic regressor in CLIP features
at a lower inference cost and within 0.1 FID of it at twice the cost, and it gives a different
colorization per noise seed.
We have not tested the four findings on other dense conditions. Code and models are available at
\url{https://github.com/AdelZakirov/ColorMF}; we hope that diversity becomes a standard metric next to FID.

{
    \small
    \bibliographystyle{ieeenat_fullname}
    \bibliography{refs}
}

\clearpage
\appendix
\section{Human preference study}
\label{sec:supp:human}

\paragraph{Protocol.}
Two-alternative forced choice without the ground truth: a participant sees two colorizations of the
same gray input (in random order; side by side on landscape screens, top and bottom on portrait
phones; neutral gray interface) and picks the one that looks like a real color photograph. There is
no ``cannot tell'' option. Pool: 300 val5k images drawn at random (seed 2026) among those whose
ground truth is not near-gray (colorfulness at least 5), shown at $256\times256$ as lossless WebP with
the original L channel, so the two images differ only in chroma. A batch has 18 pairs (12
ColorMF--DDColor, 3 ColorMF--CtrlColor, 3 DDColor--CtrlColor) and two attention checks (the ground
truth against itself with $a^*b^*$ negated), never among the first three. ColorMF is
\method-\BDstar of the main text (FD post-training and distilled autoguidance, $w=2$, $\omega=2$), seed 1; DDColor the released checkpoint in its
own pipeline at input 256; CtrlColor runs in automatic mode (DDIM, 20 steps, CFG 7), seed 1. The
first sessions showed DDColor at input 512; participants preferred input 256
(\cref{tab:supp:human}), which we kept.

\paragraph{Ethics and consent.}
The study was not reviewed by an institutional review board or an equivalent body: none was
available to the author. It is a minimal-risk perceptual task. Participants judged pairs of colorized public ImageNet photographs,
were not paid and could stop at any time. The start page explained the task; there was no separate
consent form, and starting the task was taken as consent to the anonymous use of the answers. The
study stores the choices, response times, screen orientation, a random device identifier and a
nickname (pre-filled with a random one), and no contact details; the nicknames are not used in the
analysis and will be removed from any released data.

\paragraph{Participants and analysis.}
Participants are unpaid volunteers who opened a public link shared by the author; a participant
is a device. We drop the author's own sessions and every session that failed an attention check
(18 of 386) and keep the last answer to each pair. The primary analysis uses the first batch of
each participant: some did up to eight, and later batches drift towards 50\%. This choice was made
after 112 participants, so we also give all batches. The study was not pre-registered and we
looked at the data four times while it ran: with 191, 256, 301 and 358 participants the share for
ColorMF against DDColor was 55.3, 54.9, 54.8 and 55.2\% ($p=0.018$, 0.010, 0.012 and 0.004). The
numbers here are from the last, frozen snapshot (358 participants). Intervals: two-way random-effects variance
over participants and images (Owen) and a crossed bootstrap that resamples both (4000 draws), which
also gives the two-sided $p$.

\begin{table}[h]
  \caption{\textbf{Human preference}: 358 participants, first batch each, 300 images (snapshot of
    5 November 2026). Intervals: Owen; the crossed bootstrap gives 51.8--58.6\% for ColorMF \vs DDColor.
    Bradley--Terry strengths (sum 1): ColorMF 0.396, DDColor 0.318, DDColor at input 512 0.247,
    CtrlColor 0.039. The first of the two positions is chosen in 51.5\% of all pairs.}
  \label{tab:supp:human}
  \centering\footnotesize
  \setlength{\tabcolsep}{3pt}
  \begin{tabular}{@{}lrccc@{}}
    \toprule
    pair & $n$ & first wins & 95\% & $p$ \\
    \midrule
    ColorMF \vs DDColor & 3867 & \textbf{55.2\%} & 52.6--57.8 & 0.004 \\
    ColorMF \vs CtrlColor & 1014 & 91.8\% & 89.8--93.8 & $<$0.001 \\
    DDColor \vs CtrlColor & 961 & 88.1\% & 85.4--90.8 & $<$0.001 \\
    ColorMF \vs DDColor (512) & 180 & 61.7\% & 53.4--69.9 & 0.079 \\
    \midrule
    ColorMF \vs DDColor, all batches & 4582 & 54.5\% & 51.9--57.1 & 0.009 \\
    \bottomrule
  \end{tabular}
\end{table}

\paragraph{Exploratory analyses.}
The rest of this section is descriptive and concerns ColorMF \vs DDColor (input 256); it adds no
tests to \cref{tab:supp:human}. 342 of the 358 participants judged this pair (the others saw only
the input-512 version). Shares are for the first batch unless marked ``all batches'' (4582
judgments, 342 participants), with Owen 95\% intervals in brackets.

\begin{figure*}[t]
  \centering
  \includegraphics[width=\linewidth]{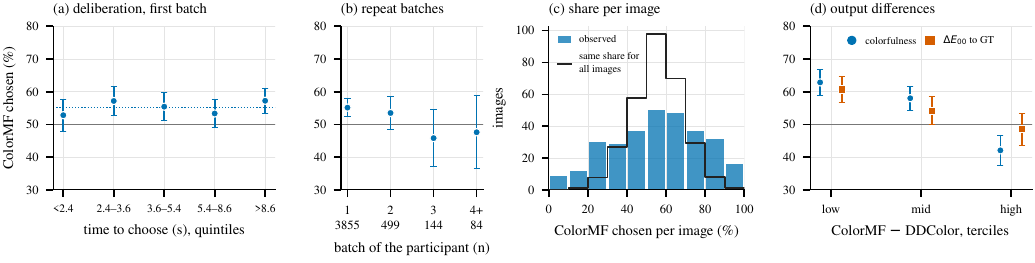}
  \caption{\textbf{Human preference, ColorMF \vs DDColor}, share of pairs where ColorMF is chosen,
    Owen 95\% intervals; gray line: 50\%. (a) By quintile of time to choose, first batch; dotted:
    the primary 55.2\%. (b) By the participant's batch number, all batches ($n$ under the labels).
    (c) Histogram of per-image shares over the 300 images (all batches) and the histogram expected if
    every image had the pooled share (binomial noise only, 2000 simulations). (d) By tercile of the
    per-image difference ColorMF minus DDColor in colorfulness and in \dE to the ground truth (all
    batches); ``low'' = ColorMF much less colorful / closer to the ground truth.}
  \label{fig:supp:human_extra}
\end{figure*}

\paragraph{Deliberation, device and order.}
Time to choose (median 4.4\,s) does not predict the choice: by quintile of time ColorMF is chosen
in 52.8, 57.2, 55.4, 53.4 and 57.2\% of pairs, from 52.8\% [48.0, 57.7] below 2.4\,s to 57.2\%
[53.4, 61.1] above 8.6\,s (\cref{fig:supp:human_extra}a), and within participants it is 55.8\%
[52.2, 59.4] for choices faster than the participant's own median and 54.6\% [51.8, 57.5] for
slower ones. With images side by side (landscape screens) ColorMF is chosen in 58.2\% [54.7, 61.7]
of 1201 pairs, with images above each other (portrait phones) in 53.9\% [51.0, 56.7] of 2666, at
similar times (median 4.1 and 4.5\,s). Only 46 participants did more than one batch; their later
batches are faster (median 3.4\,s in the second, 3.0\,s in the third) and closer to chance (53.5\%
[48.5, 58.5] in the second, 45.8\% [37.1, 54.6] in the third; all batches,
\cref{fig:supp:human_extra}b), which is why the primary analysis uses first batches. Within a
batch there is no clear drift (56.0, 56.6, 56.6, 51.6\% for positions 1--5, \ldots, 16--20). The
image shown first (left or top) is chosen in 52.1\% [50.2, 54.0] of the ColorMF--DDColor pairs; ColorMF was first in
1954 of 3867 pairs, so this bias cancels in its share.

\begin{figure*}[t]
  \centering
  \includegraphics[width=\linewidth]{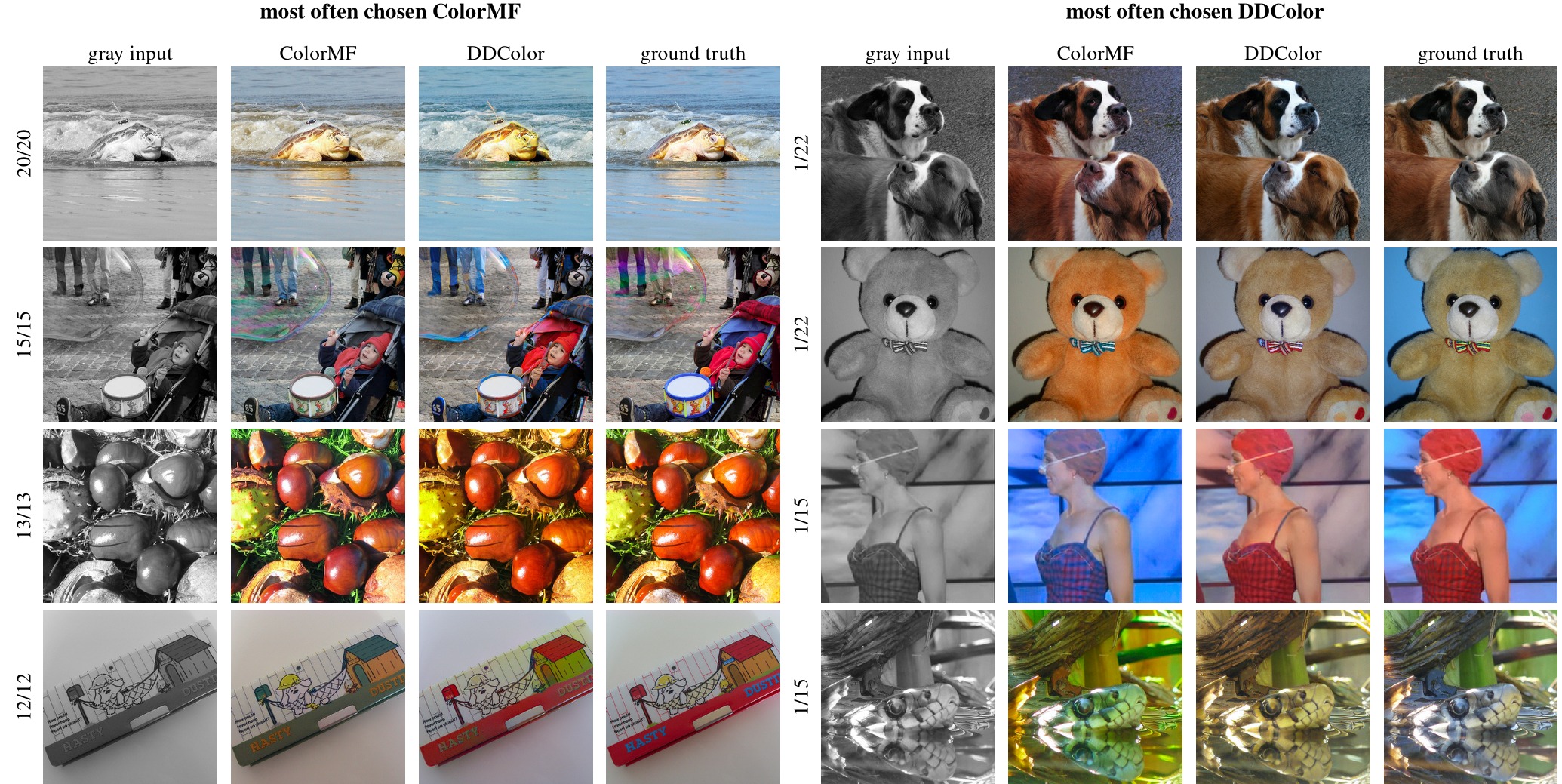}
  \caption{\textbf{Images with the strongest preference} for ColorMF (left) and for DDColor (right):
    the four highest and four lowest shrunken ColorMF shares among the 284 images with at least 10
    judgments (all batches); the number on the left is how many of the judgments chose ColorMF.
    Columns: the L channel shown to both methods, ColorMF (seed 1), DDColor, ground truth (never
    shown to participants). Images as served in the study.}
  \label{fig:supp:human_images}
\end{figure*}

\paragraph{Which images favor which method.}
With all batches each image has a median of 15 judgments (6--25). Per-image ColorMF shares spread
far more than binomial noise allows: their standard deviation is 0.23, against 0.12--0.14 (95\%
range) if every image had the pooled share of 54.5\% (\cref{fig:supp:human_extra}c). A
beta-binomial fit puts the standard deviation of the true per-image share at 0.19 around 54.4\%.
At the 5\% level, 52 images favor ColorMF and 28 favor DDColor, against 9.4 and 1.6 expected
without image differences; after shrinkage (posterior means), ColorMF is ahead on 183 images and
DDColor on 117. \Cref{fig:supp:human_images} shows the four images at each extreme. Where DDColor
wins, ColorMF tends to commit to a saturated hue that is wrong for the object (an orange
teddy bear, a blue swimming cap, a yellow-green snake); where ColorMF wins, DDColor tends to add
colors that do not belong (a red hood on a stroller, a yellow-green patch among chestnuts).

\paragraph{Agreement between participants.}
Splitting the participants at random into two halves (1000 splits, all batches) and correlating the
per-image shares of the halves gives Pearson $r=0.55$ [0.50, 0.61] (2.5--97.5 percentiles over
splits), or 0.71 [0.66, 0.75] for the full set by Spearman--Brown; the same design with no image
differences gives 0.00 [$-0.12$, 0.11]. The beta-binomial fit implies the same reliability
(0.70 at 15 judgments per image). People thus agree on which images favor which method; the
overall 55\% is an average over images with real, opposite preferences, not a coin flip on each.

\paragraph{What the choice follows.}
We regress the choice (all batches, logistic, crossed bootstrap over participants and images) on
per-image differences between the two outputs, ColorMF minus DDColor, each standardized:
colorfulness~\cite{hasler2003colorfulness}, \dE and LPIPS to the ground truth, and the global tint
error (distance between the mean $a^*b^*$ of an output and of the ground truth). The strongest
term is colorfulness, with the opposite sign to ``more color wins'': the odds of choosing ColorMF
fall by a factor of 0.67 [0.58, 0.77] per standard deviation (17.8) by which it is more colorful
than DDColor, 0.69 [0.59, 0.81] with the other terms in the model. ColorMF is the less colorful of
the two on 197 of the 300 images and is chosen there in 60.3\% [57.5, 63.1]; on the other 103 in
42.8\% [38.0, 47.5] (\cref{fig:supp:human_extra}d). So ColorMF does not lose where it is less
saturated than DDColor; it loses where it is more saturated, often with a wrong hue
(\cref{fig:supp:human_images}).
Distance to the ground truth matters less: alone, odds ratios are 0.84 [0.72, 0.96] per standard
deviation for \dE, 0.79 [0.68, 0.91] for LPIPS and 0.86 [0.75, 0.99] for tint, and ColorMF is
chosen in 60.7\% [56.8, 64.6] of pairs in the third of images where its \dE is lowest relative to
DDColor and 48.6\% [43.6, 53.5] in the third where it is highest. The three distances are strongly
correlated (Spearman 0.56--0.82), and none has an interval clear of 1 next to colorfulness. At
average differences the model still gives ColorMF 54\% (intercept odds 1.19 [1.05, 1.36]): these
four measures do not explain the overall preference.

\paragraph{Attention checks.}
19 of 702 checks in first batches failed (2.7\%; 18 sessions of 355), 23 of 846 in all batches.
Eight of the 19 failures fall on one image, an underwater lobster on sand (ILSVRC2012\_val\_00004418;
failed in 8 of 45 showings), where negation turns the blue-gray water and sand a plausible warm beige, and four on
crabs whose negated version is blue (ILSVRC2012\_val\_00000821; 4 of 59); no other image failed more
than once in first batches. Failed checks took longer than passed ones (median 3.2 \vs 2.0\,s), so they look like
genuine mistakes rather than inattention. The exclusion hardly matters: keeping the sessions whose
only failure was the lobster gives 55.1\% [52.5, 57.6] (3963 pairs), keeping all failed sessions
55.1\% [52.5, 57.7] (4077).

\section{Recipe and published numbers}
\label{sec:supp:recipev2}

The main text summarizes the recipe ablations and moves the published FIDs here.
\Cref{tab:recipe} shows the paired continuations from which the recipe was assembled. The
chroma-edge loss gives the largest FID gain ($-0.86$; $-0.89$ on a second seed, and a Fr\'echet
distance in DINOv3 features of 6.97 against 7.78 for the 20-epoch control) at a small \dE cost.
The learning-rate decay improves FID, colorfulness and diversity at once; decaying from epoch 300
instead of 500 is 0.48 FID worse. The DINOv3 input is the only change that improves FID, LPIPS and
\dE together; shifting the time sampling to $\mu=1.6$ gives larger LPIPS and \dE gains but a worse
FID, trading diversity for pixel accuracy. Representation alignment~\cite{yu2025repa} has no
effect on a converged model, but from scratch it helps: on S in the 33-epoch protocol of
\cref{tab:supp:sweeps}, FID 10.96 against 11.49, LPIPS 0.1905 against 0.1936 and \dE 12.52 against
12.73. We did not use it in the final runs, which already take DINOv3 features as an input in the
+D variants.

All continuations in \cref{tab:recipe} start from a model trained without the perceptual losses.
Their effect from scratch is small: the S model with masked guidance trained without LPIPS-VGG and
ConvNeXt losses (same seed, data order and 60-epoch schedule) reaches FID 10.54 against 10.20 at
$\omega=2$ (10.29 against 10.07 at $\omega=3$), about the run-to-run spread, with LPIPS 0.2015
against 0.2002 and \dE 12.91 against 12.95; the LPIPS-VGG training loss does not lower the
LPIPS-AlexNet we report.

\begin{table}[h]
  \caption{\textbf{Recipe ablations.} Paired 10-epoch continuations of an earlier B model (no
    guidance, DINOv3 or perceptual losses, epoch 500), same seed and data order, one change each.}
  \label{tab:recipe}
  \centering\small
  \setlength{\tabcolsep}{3.5pt}
  \begin{tabular}{@{}lccccc@{}}
    \toprule
    change & FID$\downarrow$ & LPIPS$\downarrow$ & \dE$\downarrow$ & CF & div. \\
    \midrule
    none (control) & 8.48 & 0.171 & 11.68 & 29.8 & 0.142 \\
    chroma-edge loss & \textbf{7.62} & 0.171 & 11.84 & 30.4 & 0.143 \\
    learning-rate decay & 8.09 & 0.171 & 11.75 & 32.2 & 0.146 \\
    DINOv3 input & 8.25 & 0.167 & 11.42 & 29.2 & 0.136 \\
    time sampling $\mu=1.6$ & 8.59 & \textbf{0.164} & \textbf{11.17} & 28.3 & 0.127 \\
    REPA~\cite{yu2025repa}, weight 0.5 & 8.50 & 0.171 & 11.67 & 29.7 & 0.142 \\
    \bottomrule
  \end{tabular}
\end{table}

\Cref{tab:published} lists published FIDs on the same 5k images. Absolute values are not comparable
across papers, so we also give the DDColor FID reported in the same table and the ratio; by this
ratio \method-B+D (1.09) is closer to DDColor than the published colorizers built on Stable
Diffusion or FLUX (1.28--2.10); only SeAda reports a lower FID than DDColor (0.86). The closest one-step colorizers,
SinColor~\cite{sincolor2026} and Color-Turbo~\cite{colorturbo2025}, have not released their implementations.

\begin{table}[h]
  \caption{\textbf{Published FIDs on the first 5k ImageNet validation images.} Absolute values
    are not comparable across papers (the same DDColor checkpoint scores 3.92 to 5.57), so we also
    give the DDColor FID reported \emph{in the same table} and the ratio. $^\ddagger$No public code;
    numbers as reported, not reproduced. $^\S$Code public, reproduced with our pipeline below.}
  \label{tab:published}
  \centering\footnotesize
  \setlength{\tabcolsep}{3pt}
  \begin{tabular}{@{}llccc@{}}
    \toprule
    method & type & FID & DDColor & ratio \\
    \midrule
    SeAda$^\ddagger$~\cite{seada2025} & diffusion & 3.36 & 3.92 & 0.86 \\
    MultiColor$^\ddagger$~\cite{multicolor2024} & regression & 2.17 & -- & -- \\
    L-CAD$^\S$~\cite{chang2023lcad} & diffusion & 4.36 & -- & -- \\
    Beyond Fixed Lum.$^\ddagger$~\cite{beyondluminance2026} & FLUX, 4B & 7.03 & 5.51 & 1.28 \\
    CtrlColor$^\S$~\cite{ctrlcolor2025} & SD\,1.5 & 8.87 & 5.57 & 1.59 \\
    MT-Color$^\ddagger$~\cite{mtcolor2025} & SD\,1.5 & 10.78 & 5.14 & 2.10 \\
    \midrule
    \method-B+D, our pipeline & one step & 5.32 & 4.90 & 1.09 \\
    \method-B, our pipeline & one step & 6.70 & 4.90 & 1.37 \\
    L-CAD, our pipeline & diffusion & 6.81 & 4.90 & 1.39 \\
    CtrlColor, our pipeline & SD\,1.5 & 16.59 & 4.90 & 3.39 \\
    \bottomrule
  \end{tabular}
\end{table}

\paragraph{Guidance on the earlier B model.}
Before the from-scratch factorial run of the main text, the two weak branches were compared by
fine-tuning an earlier B model (\cref{tab:supp:cfgB}): empty-condition guidance without an interval
lowers FID only at $\omega=1.25$--1.5 (8.28 at 1.25) and by saturating the colors, masked guidance lowers it by 1.1 at
$\omega=2$ with LPIPS and \dE nearly unchanged. The gain also shows in DINOv3 features (FD 6.91 at
$\omega=1$, 5.46 at $\omega=2$).

\begin{table}[h]
  \caption{\textbf{Weak condition for guidance on the earlier B model.} The earlier B model fine-tuned for 10 epochs from
    the same checkpoint (one seed). The empty-$\Lum$ branch uses the plain folded target; the masked
    branch uses the projected target of the main text (\cref{sec:method:cfg}); neither uses a guidance interval.
    LPIPS, \dE and CF of the guided rows are means of two samples. FD$_\text{D}$: Fr\'echet
    distance in DINOv3 features (seed 1; $^\ast$control continued for 20 instead of 10 epochs, same
    FID).}
  \label{tab:supp:cfgB}
  \centering\footnotesize
  \setlength{\tabcolsep}{3.5pt}
  \begin{tabular}{@{}llccccc@{}}
    \toprule
    weak cond. & $\omega$ & FID$\downarrow$ & FD$_\text{D}\downarrow$ & LPIPS$\downarrow$ & \dE$\downarrow$ & CF (38.5) \\
    \midrule
    none & -- & 8.48 & 7.78$^\ast$ & \textbf{0.171} & 11.68 & 29.8 \\
    \midrule
    empty $\Lum$ & 1 & 9.23 & -- & 0.172 & 11.61 & 29.5 \\
    & 1.5 & 7.94 & 6.78 & 0.194 & 12.39 & 41.6 \\
    & 2 & 9.12 & -- & 0.249 & 14.04 & 53.4 \\
    \midrule
    masked (ours) & 1 & 8.84 & 6.91 & 0.172 & 11.62 & 27.5 \\
    & 1.5 & 7.77 & 5.84 & 0.172 & 11.59 & 28.1 \\
    & 2 & 7.34 & 5.46 & 0.173 & 11.58 & 27.2 \\
    & 3 & \textbf{7.32} & \textbf{5.33} & 0.174 & \textbf{11.45} & 22.1 \\
    \bottomrule
  \end{tabular}
\end{table}

\paragraph{Few-step schedules.}
The two-step test of the main text uses one schedule. \Cref{tab:supp:steps} varies it on two
models (val5k). Without guidance (top: an earlier B model, the run of \cref{tab:recipe} at epoch
400, before the learning-rate decay; seed 1) every extra step makes FID worse and lowers
colorfulness, and the later the intermediate time, the worse the result. With guidance (bottom:
B+D, $\omega=2$, seeds 1 and 2) two to four steps change FID by $-0.10$ to $+0.07$, about the spread
between noise seeds ($\sigma\approx0.07$), and lower colorfulness by 0.7--1.6 at nearly unchanged
diversity (5\% lower for one schedule): no schedule is a clear gain. The ODE on the instantaneous velocity of the same network
matches the single step in FID, as in the main text.

\begin{table}[h]
  \caption{\textbf{Few-step sampling schedules}, val5k, first sample. Top: earlier B model (epoch
    400, no guidance), seed 1. Bottom: B+D, $\omega=2$, seeds 1 and 2. Each interval $[r,t]$ of the
    grid is one average-velocity step.}
  \label{tab:supp:steps}
  \centering\footnotesize
  \setlength{\tabcolsep}{2.2pt}
  \begin{tabular}{@{}lrccccc@{}}
    \toprule
    grid & NFE & FID$\downarrow$ & LPIPS$\downarrow$ & \dE$\downarrow$ & CF & div. \\
    \midrule
    \multicolumn{7}{@{}l}{\emph{B, epoch 400, no guidance:}} \\
    $1\to0$ (ours) & 1 & 8.67 & 0.170 & 11.64 & 28.6 & -- \\
    $1\to0.7\to0$ & 2 & 9.09 & 0.172 & 11.69 & 27.5 & -- \\
    $1\to0.5\to0$ & 2 & 9.33 & 0.172 & 11.71 & 27.5 & -- \\
    $1\to0.3\to0$ & 2 & 9.90 & 0.172 & 11.68 & 27.5 & -- \\
    $1\to\frac23\to\frac13\to0$ & 3 & 9.56 & 0.171 & 11.67 & 27.4 & -- \\
    ODE, $v$-head, Euler & 32 & \textbf{8.63} & \textbf{0.159} & \textbf{10.82} & 24.7 & -- \\
    \midrule
    \multicolumn{7}{@{}l}{\emph{B+D, $\omega=2$:}} \\
    $1\to0$ (ours) & 1 & 5.32 & 0.148 & 10.66 & 29.5 & 0.106 \\
    $1\to0.9\to0$ & 2 & 5.39 & 0.147 & 10.52 & 27.9 & 0.101 \\
    $1\to0.7\to0$ & 2 & 5.35 & 0.149 & 10.68 & 28.4 & 0.107 \\
    $1\to0.5\to0$ & 2 & 5.26 & 0.149 & 10.74 & 28.6 & 0.108 \\
    $1\to0.3\to0$ & 2 & 5.24 & 0.149 & 10.74 & 28.8 & 0.108 \\
    $1\to\frac23\to\frac13\to0$ & 3 & 5.22 & 0.149 & 10.75 & 28.7 & 0.109 \\
    $1\to\frac34\to\frac12\to\frac14\to0$ & 4 & 5.24 & 0.149 & 10.73 & 28.6 & 0.108 \\
    \bottomrule
  \end{tabular}
\end{table}

\begin{figure}[h]
  \centering
  \includegraphics[width=\linewidth]{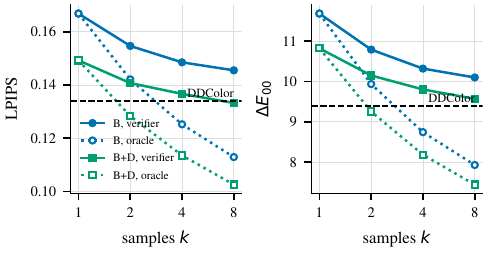}
  \caption{\textbf{Best of $k$ samples} (final models, $\omega=1.5$, val5k): the sample chosen by
    the latent verifier (solid) and by ground truth (oracle, dotted), against single-output
    DDColor.}
  \label{fig:supp:bestofk}
\end{figure}

\paragraph{Latent verifier: training and cost.}
Labels and head training share one generator pass over $10^5$ training images with 8 samples
each. Since the head reads only trunk tokens, the $u$-head can be run for the selected sample
alone: for B, whose trunk and $u$-head cost about the same, best-of-$k$ then costs $(k+1)/2$ passes
instead of $k$ (4.8 instead of 7.7\,ms per image at $k=4$). \Cref{fig:supp:bestofk} shows the
selected and the oracle sample as $k$ grows.

\paragraph{One-pass GAN-prior colorizers.}
We run GCP~\cite{wu2021gcp} and BigColor~\cite{kim2022bigcolor} from their released code and weights, on our
crops and with our metric code (\cref{tab:supp:gan}). Both condition on an ImageNet class; we predict it from the gray
input with BEiT-L/16-512 (85.6\% top-1), so they use no information ColorMF does not have (true labels
change GCP's FID by 0.08). Samples come from each method's own latent randomness: GCP's random shift
of the BigGAN latent, BigColor's random $z$ ($\sigma=3$, its multi-sample default; $\sigma=0.8$, the
setting of its ImageNet evaluation, gives nearly identical samples). GCP's FD$_{\text{CLIP}}$ is far
worse than its Inception FID suggests; it reproduces on the second seed and is not a global cast
(in a separate recomputation, matching each output's mean $a^*b^*$ to the ground truth moves it
only from 15.9 to 15.8). It comes from local
chroma: GCP warps colors from a class-conditional BigGAN sample, so objects get region-wise wrong hues,
partly gray regions and fine multicolored speckle; a light chroma blur ($\sigma=1.5$\,px) lowers GCP's
FD$_{\text{CLIP}}$ (15.9 to 12.9 in the same recomputation) while it raises every other method's (DDColor 6.15 to 8.82, B+D 6.09
to 11.39). BigColor oversaturates (CF 46.6 against 38.5). In both, the diversity of the random mode
costs quality, and samples differ mostly by a global tint.

\begin{table}[h]
  \caption{\textbf{One-pass GAN-prior colorizers} on val5k (first sample; diversity over two
    samples). Time: RTX 4090, batch 1, fp32.}
  \label{tab:supp:gan}
  \centering\footnotesize
  \setlength{\tabcolsep}{2.2pt}
  \begin{tabular}{@{}lcccccccc@{}}
    \toprule
    method & ms & FID & FD$_{\text{CLIP}}$ & LPIPS & \dE & CF & div. \\
    \midrule
    GCP, latent shift & 78 & 6.47 & 16.05 & 0.178 & 11.83 & 34.0 & 0.115 \\
    GCP, true labels & 78 & 6.39 & 16.06 & 0.177 & 11.82 & 34.3 & 0.115 \\
    GCP, no shift & 78 & 6.00 & 12.83 & 0.159 & 10.69 & 33.3 & 0 \\
    BigColor, $\sigma=3$ & 15 & 6.58 & 10.00 & 0.191 & 12.94 & 46.6 & 0.095 \\
    BigColor, $\sigma=0.8$ & 15 & 6.38 & 9.05 & 0.175 & 11.53 & 43.3 & 0.014 \\
    \midrule
    \method-B+D & 2.5 & 5.32 & 6.09 & 0.148 & 10.66 & 29.5 & 0.106 \\
    \bottomrule
  \end{tabular}
\end{table}

\section{Implementation details}
\label{sec:supp:impl}

Throughout this appendix, ``the final model'' is \method-\BDstar of the main text: B+D with FD
post-training (25k steps) and distilled autoguidance at $w=2$. Unless a caption says otherwise,
FID is of the first sample and diversity is over two samples.

\Cref{tab:supp:hparams} lists the training recipe shared by all model sizes: Muon at learning rate
$10^{-3}$, batch 256, 500 epochs with a linear decay over the last 50, a power-function EMA, the
chroma-edge and perceptual losses on the clean prediction, and masked-condition guidance with
$\log\omega\sim\mathcal U(0,\log 8)$, 25--75\% of the patches hidden and the APG projection.
\Cref{tab:supp:sizes} gives the four sizes, from 4.2M (Tiny) to 410M (L) parameters at inference,
\cref{tab:supp:psnr} PSNR and SSIM, which differ little between methods because all keep the input
lightness, and \cref{tab:supp:cost} the cost of inference and training (13--64 GPU-days per model).

\begin{table}[!ht]
  \caption{\textbf{Training recipe} shared by all model sizes.}
  \label{tab:supp:hparams}
  \centering\footnotesize
  \setlength{\tabcolsep}{3pt}
  \begin{tabular}{@{}lp{0.74\linewidth}@{}}
    \toprule
    data & ImageNet-1k, 1.12M filtered images, $256^2$ center crop, flips \\
    color space & CIELAB; predict normalized $a^*b^*$, $\Lum$ given \\
    noise & $\epsilon\sim\mathcal N(0,0.25^2 I)$, path $z_t=(1-t)\ab+t\epsilon$ \\
    time sampling & logit-normal$(0.8,0.8)$ for $t$ and $r$; $r=t$ for 50\% \\
    losses & $u$ (compound $V$) + aux.\ $v$, adaptive norm.\ $\ell/\mathrm{sg}(\ell+0.01)$ \\
    perceptual & LPIPS-VGG 0.4, ConvNeXt-V2 0.1, on $z_t-tu_\theta$ at $t<0.8$ \\
    chroma edge & weight 1, $\tau=0.02$, boundary boost 4 \\
    guidance & $\log\omega\sim\mathcal U(0,\log 8)$; $t_{\min}\sim\mathcal U(0,0.5)$, $t_{\max}\sim\mathcal U(0.5,1)$ \\
    weak cond. & 10\% of the examples, on $r=t$ rows; mask ratio $\mathcal U(0.25,0.75)$ of $16^2$ patches \\
    guided target & APG projection, $\eta=0$, per image over all pixels \\
    optimizer & Muon, lr $10^{-3}$, no weight decay, batch 256, bf16 \\
    schedule & 500 epochs, constant, linear decay to 0 over epochs 450--500 \\
    EMA & power EMA, half-lives 0.5/1/2M images; 0.5M for evaluation \\
    inference & one step, $\omega=2$, interval $[0,1]$ \\
    \bottomrule
  \end{tabular}
\end{table}

\begin{table}[h]
  \caption{\textbf{Model sizes.} Parameters at inference exclude the auxiliary $v$-head; +D adds a
    frozen DINOv3 encoder evaluated once per image, ViT-B/16 (86M) for B+D and ViT-L/16 (303M) for
    L+D.}
  \label{tab:supp:sizes}
  \centering\small
  \begin{tabular}{@{}lrrrrr@{}}
    \toprule
    & width & blocks & heads & train & inference \\
    \midrule
    Tiny & 192 & 4+4+4 & 3 & 6.1M & 4.2M \\
    S & 384 & 6+6+6 & 6 & 33.7M & 22.9M \\
    B & 768 & 8+8+8 & 12 & 175M & 118M \\
    L & 1024 & 24+8+8 & 16 & 511M & 410M \\
    \bottomrule
  \end{tabular}
\end{table}

\begin{table}[h]
  \caption{\textbf{PSNR and SSIM} (val5k, first sample; verifier rows at $\omega=1.5$). All
    methods keep the input lightness, so SSIM mostly reflects it and differs little.}
  \label{tab:supp:psnr}
  \centering\footnotesize
  \begin{tabular}{@{}lcc@{}}
    \toprule
    method & PSNR$\uparrow$ & SSIM$\uparrow$ \\
    \midrule
    DDColor & 23.57 & 0.890 \\
    \method-Tiny, $\omega=2$ & 21.13 & 0.883 \\
    \method-B, $\omega=1$ / $2$ & 22.21 / 22.46 & 0.890 / 0.893 \\
    \quad + verifier, $k=4$ / $8$ & 23.34 / 23.50 & 0.900 / 0.900 \\
    \quad + FD post-training & 23.81 & 0.910 \\
    \method-B+D, $\omega=1$ / $2$ & 22.78 / 23.15 & 0.900 / 0.902 \\
    \quad + verifier, $k=4$ / $8$ & 23.72 / \textbf{23.88} & 0.906 / 0.908 \\
    \quad + FD post-training & 23.75 & 0.908 \\
    \quad + FD + distilled AG, $w=2$ (\BDstar) & 23.12 & 0.896 \\
    \bottomrule
  \end{tabular}
\end{table}

\begin{table}[h]
  \caption{\textbf{Cost.} Inference per $256^2$ image: parameters used at inference (encoder in
    parentheses), FLOPs, and latency on one RTX 4090 (batch 64, bf16; CtrlColor: batch 8, bf16,
    its released PyTorch 1.12 code; $^\ast$UNet, ControlNet, text encoder and VAE, plus a separate
    deformable decoder). FLOPs: \texttt{torch.utils.flop\_counter}, one pass at batch 1, two per
    multiply-add, DINOv3 included. Training: GPU-days (H200 for B and L, H100 for Tiny and S). The other
    baselines of the main table were timed in their released code on the same RTX 4090: L-CAD (1450\,ms)
    in fp32 at batch 8 (fp16 autocast is no faster), GCP (78\,ms) and BigColor (15\,ms) in fp32 at
    batch 1.}
  \label{tab:supp:cost}
  \centering\footnotesize
  \setlength{\tabcolsep}{3pt}
  \begin{tabular}{@{}lcccc@{}}
    \toprule
    model & params & GFLOPs & ms & GPU-days \\
    \midrule
    DDColor & 228M & 133 & 3.6 & -- \\
    CtrlColor (20 steps) & 1.43B$^\ast$ & -- & 2720 & -- \\
    \method-Tiny & 4.2M & 2.4 & 0.14 & 13 \\
    \method-S & 22.9M & 12.6 & 0.51 & 16 \\
    \method-B & 118M & 63 & 1.9 & 26 \\
    \method-L & 410M & 219 & 6.0 & 57 \\
    \method-B+D & 118M (+86M) & 108 & 2.5 & 29 \\
    \method-L+D (ViT-L) & 410M (+303M) & 378 & 7.8 & $\sim$64 \\
    \bottomrule
  \end{tabular}
\end{table}

\section{Recipe sweeps}
\label{sec:supp:recipe}

\begin{table}[h]
  \caption{\textbf{Learning rate and perceptual weights} (S model from scratch, 30 epochs at
    constant learning rate and 3 epochs of decay, val5k). Two identical controls differ by 0.27 FID.}
  \label{tab:supp:sweeps}
  \centering\footnotesize
  \setlength{\tabcolsep}{2pt}
  \begin{tabular}{@{}lcccc@{}}
    \toprule
    setting & FID & LPIPS & \dE & CF \\
    \midrule
    lr $5\cdot10^{-4}$ & 11.63 & 0.1976 & 13.03 & 28.5 \\
    lr $10^{-3}$ (ours, 2 runs) & 11.76/11.49 & .1935/.1936 & 12.67/12.73 & 26.4/28.0 \\
    lr $2\cdot10^{-3}$ & 11.38 & 0.1939 & 12.76 & 27.2 \\
    lr $5\cdot10^{-3}$ / $10^{-2}$ & 11.59/11.69 & .1981/.1990 & 12.98/12.97 & 28.3/28.4 \\
    LPIPS weight 0.2 / 0.8 & 11.29/11.43 & .1960/.1958 & 12.88/12.84 & 28.6/28.2 \\
    ConvNeXt weight 0.3 & 11.17 & 0.1954 & 12.83 & 28.0 \\
    \bottomrule
  \end{tabular}
\end{table}

FID is flat within the run-to-run spread; LPIPS is best at the pMF values, which we keep.
The LPIPS loss carries only 2--5\% of the gradient and the ConvNeXt loss 17\% (B) to 31\% (S).
Growing the batch from 256 to 1024 after epoch 30 (which would save about 8\% of the time of a B
run) ends 0.21 FID worse after the decay; a longer EMA (1M or 2M images) is paler without better FID.

\section{Guidance in more detail}
\label{sec:supp:guidance}

\paragraph{Why the empty condition fails.}
\Cref{tab:supp:geometry} measures the guidance difference on trained models: the one-step clean
predictions with the full luminance and with the weak condition, both at $\omega=1$, on the first
1000 val5k images. With an empty luminance the difference is about as large as the prediction
itself (0.87--1.24 of its norm); with a masked luminance it is half as large (0.46--0.64), and a
fifth of its energy is parallel to the prediction, that is, a change of saturation rather than of
color. Extrapolating along the empty-condition difference therefore moves the output about as
far as the output itself, while the masked difference is a correction. For reference, with a
weakly trained model as the weak branch (autoguidance) the ratio on the earlier B model is 0.84
and 67\% is parallel.

\begin{table}[h]
  \caption{\textbf{Size and direction of the guidance difference} $d=x_c-x_w$ between the clean
    predictions with the full and with the weak condition ($\omega=1$, 1000 val5k images, mean over
    images). Parallel: share of $\lVert d\rVert^2$ along $x_c$. S: the cells of
    \cref{tab:supp:scratch}; earlier B: the fine-tuned models of the weak-condition comparison on
    the earlier B model.}
  \label{tab:supp:geometry}
  \centering\footnotesize
  \setlength{\tabcolsep}{4pt}
  \begin{tabular}{@{}llcc@{}}
    \toprule
    model & weak condition & $\lVert d\rVert/\lVert x_c\rVert$ & parallel \\
    \midrule
    earlier B & empty & 1.24 & 32\% \\
    S, no projection in training & empty & 0.87 & 72\% \\
    S, projection in training & empty & 1.06 & 39\% \\
    \midrule
    earlier B & masked & 0.62 & 18\% \\
    S, no projection in training & masked & 0.46 & 18\% \\
    S, projection in training (ours) & masked & 0.50 & 19\% \\
    final B & masked & 0.64 & 22\% \\
    \bottomrule
  \end{tabular}
\end{table}

\begin{table*}[t]
  \caption{\textbf{Guidance from scratch: weak condition $\times$ projection} (S model, 60 epochs
    including the learning-rate decay, same seed and data order; val5k, two samples). Projection:
    only the component of the guidance direction orthogonal to the conditional clean prediction
    enters the target. Interval: guidance at inference only for $t\in[0.1,0.7]$, otherwise at all
    noise levels. FD$_{\text{D}}$: Fr\'echet distance in DINOv3 features. A second training run of four
    cells is in \cref{tab:supp:scratchseed}.}
  \label{tab:supp:scratch}
  \centering\footnotesize
  \setlength{\tabcolsep}{5pt}
  \begin{tabular}{@{}llccccccc@{}}
    \toprule
    weak branch & proj. & $\omega$, interval & FID & FD$_{\text{D}}$ & LPIPS & \dE & CF & div. \\
    \midrule
    none & -- & -- & 10.74 & 9.26 & 0.1936 & 12.79 & 30.9 & 0.172 \\
    \midrule
    empty & -- & 1 & 11.31 & -- & 0.1984 & 12.92 & 32.1 & 0.176 \\
    empty & -- & 2, $[0.1,0.7]$ & 10.95 & -- & 0.2009 & 13.09 & 31.4 & 0.181 \\
    empty & -- & 2 & 12.65 & -- & 0.2350 & 14.24 & 44.7 & 0.224 \\
    empty & -- & 3 & 17.18 & -- & 0.2651 & 15.55 & 52.2 & 0.239 \\
    empty & -- & 5 & 22.23 & -- & 0.2900 & 16.91 & 60.1 & 0.249 \\
    \midrule
    empty & \checkmark & 1 & 10.85 & -- & 0.2015 & 13.29 & 32.3 & 0.186 \\
    empty & \checkmark & 2, $[0.1,0.7]$ & 10.51 & -- & 0.2021 & 13.19 & 30.2 & 0.183 \\
    empty & \checkmark & 2 & 10.30 & -- & 0.1903 & 12.30 & 21.9 & 0.142 \\
    empty & \checkmark & 3 & 10.80 & -- & 0.1847 & 11.87 & 13.0 & 0.094 \\
    empty & \checkmark & 5 & 11.90 & -- & 0.1852 & 11.64 & 8.3 & 0.058 \\
    \midrule
    masked & -- & 1 & 10.64 & -- & 0.1938 & 12.79 & 30.5 & 0.172 \\
    masked & -- & 2, $[0.1,0.7]$ & 10.50 & -- & 0.1961 & 12.91 & 30.9 & 0.177 \\
    masked & -- & 2 & 10.29 & -- & 0.2032 & 13.02 & 34.6 & 0.192 \\
    masked & -- & 3 & 10.71 & -- & 0.2200 & 13.45 & 38.8 & 0.211 \\
    masked & -- & 5 & 12.41 & -- & 0.2485 & 14.26 & 44.7 & 0.229 \\
    \midrule
    masked (ours) & \checkmark & 1 & 10.75 & -- & 0.2006 & 13.18 & 33.6 & 0.188 \\
    masked (ours) & \checkmark & 2, $[0.1,0.7]$ & 10.61 & -- & 0.1994 & 13.06 & 32.0 & 0.184 \\
    masked (ours) & \checkmark & 2 & 10.20 & 8.52 & 0.1998 & 12.94 & 31.6 & 0.184 \\
    masked (ours) & \checkmark & 3 & 10.07 & 8.46 & 0.1981 & 12.67 & 27.6 & 0.172 \\
    masked (ours) & \checkmark & 5 & 10.27 & -- & 0.1913 & 12.17 & 18.5 & 0.129 \\
    \bottomrule
  \end{tabular}
\end{table*}

The adoption rule, fixed before the runs, required a FID gain above the noise, LPIPS and \dE
within the noise, and a gain in FD$_{\text{D}}$.
Masked guidance met it at epoch 30 (at epoch 50 on FID and the pixel metrics; FD$_{\text{D}}$ was
not measured there) and on FID and FD$_{\text{D}}$ at epoch 60, but not on
LPIPS after the decay (+3\%); empty-condition guidance failed it everywhere.
The factorial run (\cref{tab:supp:scratch}) separates the two parts of the weak branch. Without the
projection the empty condition oversaturates and fails at every weight; with it, it lowers FID
(10.30 at $\omega=2$) by paling the samples and removing diversity, more so as $\omega$ grows (CF 21.9
and 13.0, diversity $-17\%$ and $-45\%$ at $\omega=2$ and 3). The mask without the projection gives
the same FID at $\omega=2$ (10.29) with more saturated colors (CF 34.6) and degrades from $\omega=3$
(10.71, CF 38.8). Only the combination keeps colorfulness and diversity near the unguided values
and keeps improving in Inception FID up to $\omega=3$ (10.07). In CLIP features it does not: over
the two runs the unguided model scores 9.96, the combination 10.10 at $\omega=1$ (one run), 10.33
at $\omega=2$ and 11.21 at $\omega=3$ (\cref{tab:supp:scratchseed}), while on the final B+D model FD$_\text{CLIP}$ falls from
6.33 at $\omega=1$ to 6.14, 6.09 and 6.11 at $\omega=1.5$, 2 and 3, and on the final B model from
7.86 to 7.61 at $\omega=2$.

\Cref{tab:supp:scratchseed} repeats four cells with a second training run (other initialization and
data order). FID moves by 0.03--0.24 between runs, and every conclusion above holds on both: the
projected empty condition pales (CF 22 at $\omega=2$, 13 at $\omega=3$), the mask alone saturates and
degrades from $\omega=3$, where it is worse than no guidance in LPIPS and \dE (0.223, 13.65 \vs
0.194, 12.93 in the second run), and the interval $[0.1,0.7]$ is worse than guidance at all noise
levels. Over the two runs the combination is 0.2--0.3 FID ahead of either part at $\omega=2$ and
0.8--0.9 ahead at $\omega=3$. In CLIP features guidance does not help at this scale: the unguided
model is the best, the combination is the best guided variant at $\omega=2$, the empty-condition
variants are about a point behind (11.77 without the projection, one run), $\omega=3$ is worse than
$\omega=2$ for every weak branch, and the two runs of one cell differ by up to 1.2.

\begin{table*}[t]
  \caption{\textbf{Guidance factorial, two training runs} (S from scratch, 60 epochs; val5k, first
    sample). FID of the first run (\cref{tab:supp:scratch}), of the second, and their mean; CF (two
    samples) and FD$_\text{CLIP}$ of the two runs.}
  \label{tab:supp:scratchseed}
  \centering\footnotesize
  \setlength{\tabcolsep}{5pt}
  \begin{tabular}{@{}llcccccc@{}}
    \toprule
    weak branch & proj. & $\omega$, interval & run 1 & run 2 & mean & CF & FD$_\text{CLIP}$ \\
    \midrule
    none & -- & -- & 10.74 & 10.53 & 10.63 & 30.9 / 31.0 & 10.28 / 9.63 \\
    \midrule
    empty & \checkmark & 2 & 10.30 & 10.33 & 10.31 & 21.9 / 22.4 & 11.33 / 11.07 \\
    empty & \checkmark & 2, $[0.1,0.7]$ & 10.51 & 10.60 & 10.56 & 30.2 / 30.0 & -- \\
    empty & \checkmark & 3 & 10.80 & 10.92 & 10.86 & 13.0 / 12.6 & 12.69 / 12.04 \\
    \midrule
    masked & -- & 2 & 10.29 & 10.48 & 10.38 & 34.6 / 35.9 & 10.27 / 10.84 \\
    masked & -- & 3 & 10.71 & 10.95 & 10.83 & 38.8 / 40.3 & 10.66 / 11.88 \\
    \midrule
    masked (ours) & \checkmark & 2 & 10.20 & 10.01 & \textbf{10.11} & 31.6 / 30.5 & 10.45 / 10.21 \\
    masked (ours) & \checkmark & 2, $[0.1,0.7]$ & 10.61 & 10.46 & 10.54 & 32.0 / 30.8 & -- \\
    masked (ours) & \checkmark & 3 & 10.07 & 9.92 & \textbf{10.00} & 27.6 / 25.8 & 11.28 / 11.14 \\
    \bottomrule
  \end{tabular}
\end{table*}

\begin{table}[h]
  \caption{\textbf{Masked guidance with the DINOv3 input} (an earlier B+D model, 60 epochs after the
    epoch-500 B, continued for 10 epochs with masked guidance or without it; both arms then decay the
    learning rate to zero over 3 epochs; val5k).}
  \label{tab:supp:cfgsemantic}
  \centering\footnotesize
  \setlength{\tabcolsep}{3pt}
  \begin{tabular}{@{}lcccccc@{}}
    \toprule
    model & $\omega$ & FID & LPIPS & \dE & CF & div. \\
    \midrule
    control, no guidance & -- & 6.74 & 0.1626 & 11.54 & 32.2 & 0.137 \\
    masked guidance & 1 & 6.75 & 0.1618 & 11.44 & 31.1 & 0.133 \\
    & 1.5 & 6.45 & 0.1613 & 11.31 & 30.7 & 0.128 \\
    & 2 & \textbf{6.35} & 0.1612 & 11.22 & 29.0 & 0.120 \\
    & 3 & 6.40 & \textbf{0.1597} & \textbf{11.09} & 23.4 & 0.099 \\
    \bottomrule
  \end{tabular}
\end{table}

With the DINOv3 input the gain survives the decay without a pixel cost: at $\omega=2$ FID $-0.40$,
LPIPS $-0.001$, \dE $-0.32$; the price is paler colors and lower diversity.

\paragraph{Does the projection alone rescue the empty condition?}
Part of the mask $\times$ projection question can be answered with the model trained with
empty-condition guidance (earlier B, 10 epochs, empty-condition guidance): run with $\omega=1$ and with an empty
luminance, and guided at inference with only the component orthogonal to the conditional prediction
(APG, $\eta=0$, two passes), it is worse than no guidance at every weight
(\cref{tab:supp:emptyapg}). Applied only at inference, the projection does not make the empty
condition useful; trained into the target it lowers FID, but by paling the colors (\cref{tab:supp:scratch}).

\begin{table}[h]
  \caption{\textbf{Empty-condition guidance with the APG projection at inference} (earlier B fine-tuned
    10 epochs with empty-$\Lum$ guidance; val5k).}
  \label{tab:supp:emptyapg}
  \centering\footnotesize
  \setlength{\tabcolsep}{3pt}
  \begin{tabular}{@{}lccccc@{}}
    \toprule
    guidance & FID & LPIPS & \dE & CF & div. \\
    \midrule
    none ($\omega=1$) & \textbf{9.23} & \textbf{0.172} & \textbf{11.61} & 29.5 & 0.137 \\
    APG projection, weight 1.25 & 9.60 & 0.177 & 11.63 & 31.0 & 0.148 \\
    APG projection, weight 1.5 & 10.77 & 0.196 & 12.16 & 34.1 & 0.181 \\
    APG projection, weight 2 & 13.51 & 0.244 & 13.60 & 43.1 & 0.252 \\
    plain two-pass guidance, weight 1.5 & 10.67 & 0.204 & 12.56 & 40.7 & 0.195 \\
    \bottomrule
  \end{tabular}
\end{table}

\begin{table}[h]
  \caption{\textbf{Guidance with a separate weak model at inference} (earlier B model after the
    learning-rate decay; projection as in APG with $\eta=0$, weight 1.5). Cost: extra pass of the
    weak model.}
  \label{tab:supp:apg}
  \centering\footnotesize
  \setlength{\tabcolsep}{3pt}
  \begin{tabular}{@{}lccccc@{}}
    \toprule
    weak model & FID & LPIPS & \dE & CF & cost \\
    \midrule
    none & 8.09 & 0.1710 & 11.75 & 32.2 & 1$\times$ \\
    earlier checkpoint, autoguidance & 7.49 & 0.1875 & 12.48 & 43.3 & 2$\times$ \\
    B, 105k steps, projected & 7.34 & 0.1681 & 11.54 & 32.8 & 2$\times$ \\
    S, 52k steps, projected & \textbf{7.27} & \textbf{0.1674} & \textbf{11.52} & 32.9 & 1.27$\times$ \\
    Tiny, 26k steps, projected & 7.45 & 0.1686 & 11.55 & 33.3 & 1.08$\times$ \\
    untrained (zero output), projected & 8.09 & 0.1710 & 11.75 & 32.2 & -- \\
    \bottomrule
  \end{tabular}
\end{table}

A trained weak model works only with the projection (plain autoguidance oversaturates) and any
briefly trained small model suffices.
Its FID gain does not show in DINOv3 features (8.04 \vs 7.73 for the unguided epoch-500 model),
unlike that of masked guidance.
Guiding a model trained without masking by a masked luminance at inference hurts (FID 9.8--10.6
\vs 8.09) and a blurred one helps FID slightly (7.89) at a worse LPIPS (0.178 \vs 0.171): the
weak condition has to be seen in training.
Guiding the B+D model against itself with the DINOv3 tokens removed oversaturates, because
the model never saw that input in training.

\paragraph{Saturation of B+D.}
Plain autoguidance on top of the B+D model shows that its low colorfulness is an operating point on
the LPIPS side of a trade-off rather than a missing capability (\cref{tab:supp:saturation}).
With its own epoch-10 checkpoint as the weak model, CF rises to the ground-truth level at
unchanged FID; LPIPS and \dE get worse, because bolder colors are wrong more often.
At $\omega=1$, guidance by the Tiny model reaches the same saturation and slightly improves FID.
Distilling it into the model costs one pass instead of two. The student is the B+D model (or its FD
post-trained version, which gives \method-\BDstar) with $w$ as one more
zero-initialized input. It regresses its one-step output onto the guided output of the two frozen
teachers on the same noise, using only lightness images (20k steps, 1.4\,h on one GPU).
It traces a compressed but better trade-off: at the ground-truth saturation it loses less LPIPS and
\dE than its teacher and keeps FID. Its $w=1$ drifts slightly from the source model (CF 31.9).

\paragraph{Hue.}
\label{sec:supp:saturation-hue}
Saturation is not the only difference to the ground truth. Over val5k our colors are also cooler
(\cref{tab:supp:hue}): B+D halves the warm mean of ImageNet ($b^\ast$ $+4.5$ \vs $+8.4$) and puts 22\%
of its color mass on cyan and blue against 15\% in the ground truth; DDColor matches the
ground-truth statistics. FD post-training corrects most of the hue shift but not the chroma;
distilled autoguidance restores the chroma and corrects the hue only partly. Distilling
autoguidance with the FD post-trained model as the strong teacher (same recipe, same weak model)
combines both: at $w=2$ it has FID 5.14, CF 37.2 and the hue statistics closest to the ground truth
among our models, and it is better than the first distillation on FID, LPIPS and \dE
(\cref{tab:supp:saturation}). Reds remain slightly under-represented (mean $a^\ast$ $+0.9$ \vs
$+1.65$).

\begin{table}[h]
  \caption{\textbf{Color statistics over val5k} (seed 1, $\omega=2$). Means of CIELAB $a^\ast$,
    $b^\ast$ and chroma $C$ over all pixels; hue shares weighted by chroma over pixels with $C>5$. AG: distilled autoguidance, $w=2$.}
  \label{tab:supp:hue}
  \centering\footnotesize
  \setlength{\tabcolsep}{3pt}
  \begin{tabular}{@{}lccccccc@{}}
    \toprule
    & $a^\ast$ & $b^\ast$ & $C$ & red & yellow & green & cyan+blue \\
    \midrule
    ground truth & 1.65 & 8.39 & 16.6 & 0.23 & 0.44 & 0.15 & 0.15 \\
    DDColor & 1.77 & 8.54 & 17.0 & 0.22 & 0.47 & 0.12 & 0.16 \\
    \midrule
    B+D & 0.31 & 4.46 & 12.4 & 0.19 & 0.39 & 0.17 & 0.22 \\
    \quad + FD & 0.63 & 5.52 & 13.0 & 0.20 & 0.42 & 0.16 & 0.18 \\
    \quad + AG & 0.66 & 6.78 & 16.1 & 0.19 & 0.41 & 0.17 & 0.19 \\
    \quad + FD + AG & 0.88 & 7.34 & 16.0 & 0.20 & 0.43 & 0.17 & 0.17 \\
    B & 0.57 & 4.63 & 12.1 & 0.20 & 0.40 & 0.15 & 0.20 \\
    \quad + FD & 0.55 & 5.69 & 11.8 & 0.20 & 0.45 & 0.16 & 0.16 \\
    \bottomrule
  \end{tabular}
\end{table}

\begin{figure*}[t]
  \centering
  \includegraphics[width=0.66\linewidth]{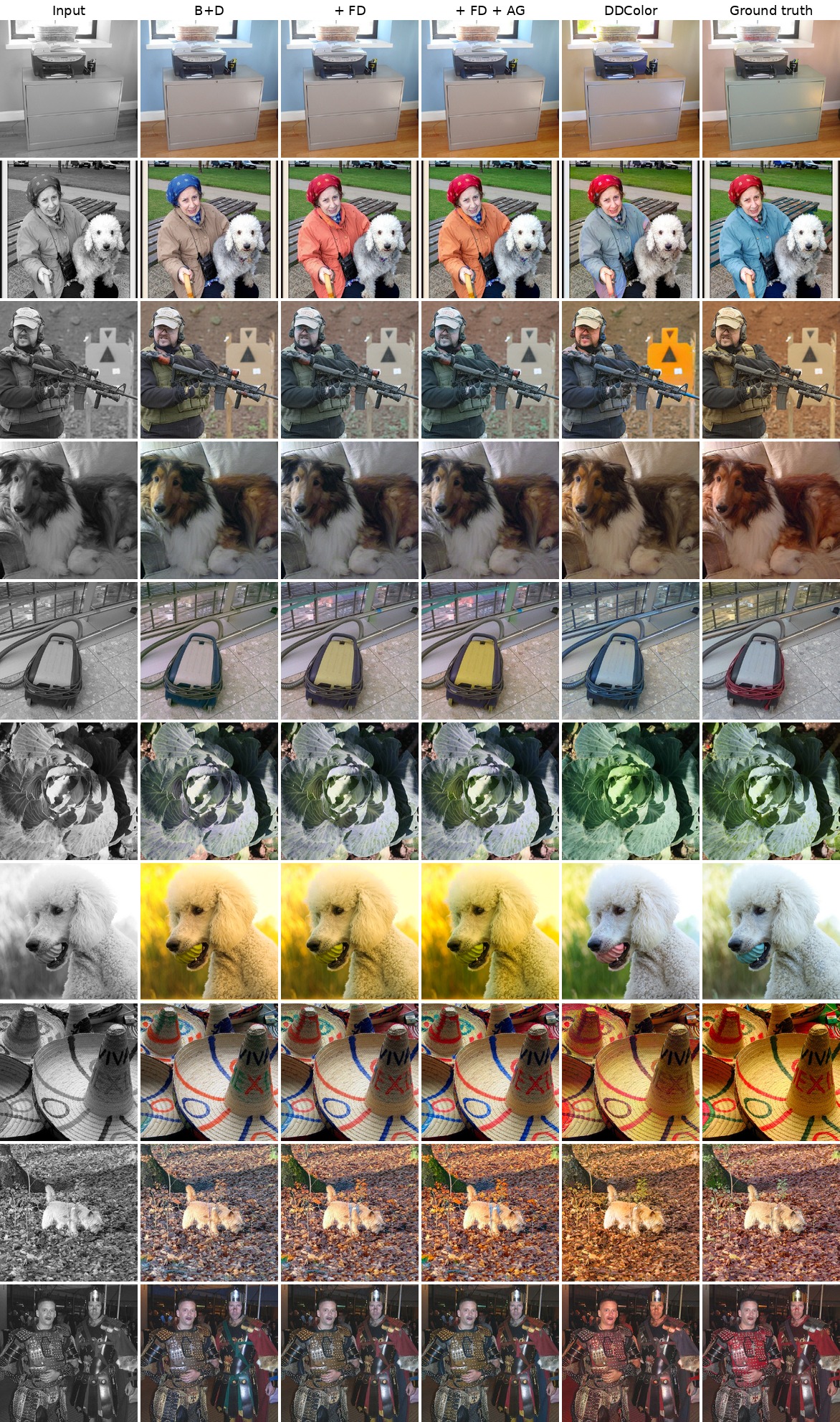}
  \caption{\textbf{FD post-training and distilled autoguidance on random images} (val5k,
    fixed-seed draw, seed 1, $\omega=2$; AG: $w=2$). FD changes hues towards the ground-truth
    statistics (red instead of blue headscarf, red instead of green cloak); autoguidance then makes
    the colors bolder without changing them. Over val5k B+D is cooler than the ground truth and FD
    with autoguidance removes most of this bias (\cref{tab:supp:hue}).}
  \label{fig:supp:saturation}
\end{figure*}

\begin{table}[h]
  \caption{\textbf{Autoguidance on the B+D model} (one step, two passes, no projection).
    Middle block: distilled into one pass. Bottom block: FD post-trained B+D (step 25k) and
    autoguidance distilled into it. val5k; LPIPS, \dE and CF are means of seeds 1 and 2, except in
    the three rows with $w=1$ (first sample); ground-truth CF 38.5.}
  \label{tab:supp:saturation}
  \centering\footnotesize
  \setlength{\tabcolsep}{3pt}
  \begin{tabular}{@{}cllccccc@{}}
    \toprule
    $\omega$ & weak model & $w$ & FID & LPIPS & \dE & CF & div. \\
    \midrule
    2 & none & 1 & 5.32 & 0.148 & 10.66 & 29.5 & 0.106 \\
    2 & epoch 10 & 1.15 & 5.30 & 0.152 & 10.82 & 32.6 & 0.113 \\
    2 & epoch 10 & 1.3 & 5.31 & 0.158 & 11.01 & 35.4 & 0.120 \\
    2 & epoch 10 & 1.5 & 5.37 & 0.166 & 11.32 & 39.2 & 0.130 \\
    1 & none & 1 & 5.68 & 0.152 & 11.05 & 33.2 & 0.126 \\
    1 & Tiny & 1.3 & 5.52 & 0.159 & 11.29 & 38.8 & 0.133 \\
    \midrule
    2 & distilled, 1 pass & 1.5 & 5.26 & 0.156 & 10.95 & 35.9 & 0.122 \\
    2 & distilled, 1 pass & 2 & 5.25 & 0.159 & 11.07 & 38.2 & 0.129 \\
    \midrule
    2 & FD, none & 1 & \textbf{5.10} & \textbf{0.138} & \textbf{9.87} & 30.1 & 0.074 \\
    2 & FD + distilled & 1.5 & 5.13 & 0.148 & 10.27 & 36.2 & 0.085 \\
    2 & FD + distilled & 2 & 5.14 & 0.150 & 10.33 & 37.2 & 0.088 \\
    \bottomrule
  \end{tabular}
\end{table}

\section{Verifier and post-training}
\label{sec:supp:select}

A non-learned verifier, choosing the sample whose DINOv3 features are most typical of real
images, makes FID worse (8.46 to 8.91) and prefers saturated samples; the learned head is
needed.
Training the head on \dE or on a mix with LPIPS changes little (the two correlate at 0.91 within
an image).
On earlier models the head preferred pale samples; more labels ($10^5\times8$ instead of
$2\cdot10^4\times4$) reduce the drift and a colorfulness term in the score (weight 0.25) removes it;
the final models do not lose colorfulness under selection.

FD post-training cannot keep diversity: anchoring the sample-to-sample difference to the source
model either freezes the model (FID 8.5--8.9) or keeps diversity (0.12 instead of 0.10) at a
worse FID (7.11 \vs 6.81) and worse best-of-2; mixing in the mean-flow loss keeps diversity
(0.15) but loses a third to most of the FID gain (7.6--8.4, from 9.13 without and 6.8--6.9 with
plain FD).
FD also absorbs the other improvements: after it, the learning-rate decay adds 0.09 and
autoguidance nothing in FID (distilled autoguidance on top of FD still restores the
saturation, \cref{sec:supp:saturation-hue}).

\section{Data and evaluation}
\label{sec:supp:data}

The training set excludes grayscale, negative and oddly tinted images and duplicates (1.12M of
1.28M images); its color statistics match those of val5k without its grayscale images (median
chroma 14.7 \vs 14.8, share of very colorful images 8.1\% \vs 8.7\%), so the filter does not
remove vivid images.
The training images are stored resized to 256 pixels on the short side as JPEG with 4:2:0 chroma
subsampling, which slightly blurs and desaturates the targets (\dE 2.1 and colorfulness 40.3 to
38.8 on re-encoded validation images) and may explain part of the low colorfulness of our models.
The validation set is not filtered: 2.5\% of val5k is grayscale; removing it changes FID little
(an early B checkpoint 8.66 to 8.75, DDColor 4.90 to 5.05).
The training and validation lists do not overlap.

\paragraph{DDColor's protocol.}
To place \method in DDColor's own table~\cite{kang2023ddcolor}, we ran our models through DDColor's
inference script with only the model replaced (\cref{tab:supp:ddcolorproto}). Each original image is
stretched to the model input and the predicted chroma is upsampled to the original size and combined
with the original lightness. FID (DDColor's code, torchvision Inception), CF, $\Delta$CF (difference
of dataset means) and PSNR are computed at the original size against the original images. The ground-truth
colorfulness of the first 5k images, 38.21, equals the value implied by their table, so the image set
and resolution match. The released DDColor checkpoint, run the same way, scores better than its
published row, so we list it next to ours. On val50k the ground-truth colorfulness implied by their table (39.09)
differs from ours (38.39), and we could not identify the cause.

\begin{table*}[t]
  \caption{\textbf{\method in DDColor's Table 1}~\cite{kang2023ddcolor} (ImageNet, first 5k and all
    50k validation images, original resolution, DDColor's metric code). Upper block: as published
    ($^\diamond$in its own paper, on the same benchmark; no public code).
    Lower block: our run of the same protocol, including the released DDColor checkpoint (input 512).
    One sample per image, $\omega=2$. Autoguidance costs a second pass; its distilled version does not.}
  \label{tab:supp:ddcolorproto}
  \centering\footnotesize
  \setlength{\tabcolsep}{4pt}
  \begin{tabular}{@{}lcccccccc@{}}
    \toprule
    & \multicolumn{4}{c}{val5k} & \multicolumn{4}{c}{val50k} \\
    \cmidrule(lr){2-5}\cmidrule(l){6-9}
    method & FID$\downarrow$ & CF & $\Delta$CF$\downarrow$ & PSNR$\uparrow$ & FID$\downarrow$ & CF & $\Delta$CF$\downarrow$ & PSNR$\uparrow$ \\
    \midrule
    CIC~\cite{zhang2016colorful} & 8.72 & 31.60 & 6.61 & 22.64 & 19.17 & 43.92 & 4.83 & 20.86 \\
    InstColor~\cite{su2020instance} & 8.06 & 24.87 & 13.34 & 23.28 & 7.36 & 27.05 & 12.04 & 22.91 \\
    DeOldify & 6.59 & 21.29 & 16.92 & 24.11 & 3.87 & 22.83 & 16.26 & 22.97 \\
    Wu \etal~\cite{wu2021gcp} & 5.95 & 32.98 & 5.23 & 21.68 & 3.62 & 35.13 & 3.96 & 21.81 \\
    ColTran~\cite{kumar2021coltran} & 6.44 & 34.50 & 3.71 & 20.95 & 6.14 & 35.50 & 3.59 & 22.30 \\
    CT$^2$~\cite{weng2022ct2} & 5.51 & 38.48 & 0.27 & 23.50 & 4.95 & 39.96 & 0.87 & 22.93 \\
    BigColor~\cite{kim2022bigcolor} & 5.36 & 39.74 & 1.53 & 21.24 & 1.24 & 40.01 & 0.92 & 21.24 \\
    ColorFormer~\cite{ji2022colorformer} & 4.91 & 38.00 & 0.21 & 23.10 & 1.71 & 39.76 & 0.67 & 23.00 \\
    DDColor-tiny & 4.38 & 37.66 & 0.55 & 23.54 & 1.23 & 37.72 & 1.37 & 23.63 \\
    DDColor-large & 3.92 & 38.26 & 0.05 & 23.85 & 0.96 & 38.65 & 0.44 & 23.74 \\
    MultiColor$^\diamond$~\cite{multicolor2024} & 2.17 & 38.24 & 0.03 & 24.69 & 0.42 & 38.89 & 0.20 & 24.58 \\
    \midrule
    DDColor-large, released, our run & 3.34 & 40.48 & 2.28 & 23.25 & 0.529 & 40.71 & 2.32 & 23.20 \\
    \method-B & 4.08 & 28.61 & 9.60 & 22.43 & 0.715 & 28.88 & 9.50 & 22.41 \\
    \method-B+D & 3.50 & 29.13 & 9.08 & 23.11 & 0.564 & 29.49 & 8.89 & 23.07 \\
    \quad + autoguidance, $w{=}1.3$ & 3.61 & 34.64 & 3.57 & 22.57 & -- & -- & -- & -- \\
    \quad + autoguidance, $w{=}1.5$ & 3.80 & 38.31 & 0.10 & 22.11 & -- & -- & -- & -- \\
    \quad + distilled autoguidance, $w{=}2$ & 3.64 & 37.38 & 0.83 & 22.41 & -- & -- & -- & -- \\
    \quad + FD post-training & 3.32 & 29.56 & 8.65 & 23.70 & 0.529 & 29.92 & 8.46 & 23.67 \\
    \quad + FD + distilled autoguidance, $w{=}2$ & 3.44 & 36.26 & 1.95 & 23.04 & 0.527 & 36.76 & 1.63 & 23.01 \\
    \bottomrule
  \end{tabular}
\end{table*}

\paragraph{Full validation set.}
On all 50k validation images, in our pipeline (\cref{tab:supp:val50k}), the ranking matches val5k.
FID on images 5{,}001--50{,}000 differs from the full set by 0.05 at most, so choosing settings on
val5k did not bias the estimates. The FD step of B+D was chosen on images 5{,}001--15{,}000; on
images 15{,}001--50{,}000, which exclude them, FID is 1.297 without FD, 1.242 with FD and 1.209 with
FD and distilled autoguidance, the same gains as on 5{,}001--50{,}000 (0.055 and 0.088 \vs 0.053 and
0.088). With its step chosen on held-out images, FD post-training of B+D
lowers FID in all three implementations (1.122 to 1.070 with pytorch-fid); at the end of its
schedule (step 50k) it was worse than no post-training (1.284) with the TF-Inception
implementations. FD with distilled autoguidance has our best TF-Inception FID (1.032) and, with
DDColor's FID code, is below DDColor (0.446 \vs 0.474).

\begin{table*}[t]
  \caption{\textbf{ImageNet val50k in our pipeline} (center crop $256^2$; FID of the first sample,
    the per-image columns are means of two samples) with three FID implementations
    (clean-fid:~\cite{parmar2022cleanfid}). Held-out: images 5{,}001--50{,}000, not used to choose the recipe or
    $\omega$, except for the B+D FD rows, whose step (25k) was chosen on images 5{,}001--15{,}000
    (text: the same gains on 15{,}001--50{,}000). Ground-truth CF 38.7. FD post-training of B: last step.}
  \label{tab:supp:val50k}
  \centering\footnotesize
  \setlength{\tabcolsep}{4pt}
  \begin{tabular}{@{}lcccccccccc@{}}
    \toprule
    model & pytorch-fid & clean-fid & DDColor code & held-out & LPIPS & \dE & CF & PSNR & SSIM & div. \\
    \midrule
    DDColor~\cite{kang2023ddcolor} & \textbf{0.835} & \textbf{0.826} & 0.474 & \textbf{0.880} & \textbf{0.134} & \textbf{9.43} & 40.6 & 23.56 & 0.890 & 0 \\
    \method-Tiny, $\omega{=}2$ & 5.504 & 5.445 & 1.466 & 5.545 & 0.208 & 13.18 & 28.2 & 21.14 & 0.882 & 0.179 \\
    \method-B, $\omega{=}1$ & 1.963 & 1.958 & 0.620 & 2.004 & 0.168 & 11.82 & 32.7 & 22.21 & 0.889 & 0.141 \\
    \method-B, $\omega{=}2$ & 1.719 & 1.720 & 0.593 & 1.759 & 0.167 & 11.58 & 29.2 & 22.46 & 0.892 & 0.127 \\
    \quad + FD post-training & 1.491 & 1.386 & 0.578 & 1.537 & 0.142 & 9.82 & 27.9 & \textbf{23.76} & \textbf{0.909} & 0.036 \\
    \method-B+D, $\omega{=}1$ & 1.338 & 1.282 & 0.524 & 1.378 & 0.153 & 11.08 & 33.5 & 22.78 & 0.899 & 0.127 \\
    \method-B+D, $\omega{=}2$ & 1.122 & 1.092 & 0.465 & 1.165 & 0.149 & 10.69 & 29.8 & 23.13 & 0.901 & 0.107 \\
    \quad + FD post-training & 1.070 & 1.007 & \textbf{0.437} & 1.112 & 0.138 & 9.87 & 30.3 & \textbf{23.76} & 0.907 & 0.074 \\
    \quad + FD + distilled AG, $w{=}2$ & 1.032 & 0.980 & 0.446 & 1.077 & 0.149 & 10.31 & 37.3 & 23.12 & 0.895 & 0.088 \\
    \bottomrule
  \end{tabular}
\end{table*}

\section{Other test sets}
\label{sec:supp:testsets}

\paragraph{COCO-Stuff.}
DDColor also reports zero-shot results on the 5{,}000 COCO-Stuff validation images (COCO val2017). We ran
the models trained on ImageNet on the same images, unfiltered, in both protocols
(\cref{tab:supp:coco}). The ground-truth colorfulness, 38.24, equals the value implied by DDColor's
table (38.48 $-$ 0.24), so the image set matches. The ImageNet ranking holds with a wider gap: in its
own protocol the released DDColor leads our final model by 0.19 FID (0.65 in ours), while the final
model is ahead of every published row of DDColor's table. On these multi-object scenes the
ImageNet-22k backbone helps more, and B without pretrained features loses most; FD post-training
again gives the best PSNR and SSIM and matches DDColor's LPIPS (0.136 \vs 0.135).

\begin{table}[h]
  \caption{\textbf{COCO-Stuff validation, zero-shot} (5{,}000 images, models trained on ImageNet).
    Left: DDColor's protocol and code at the original size; upper block as published in DDColor's
    Table 1, lower block our runs (DDColor: released checkpoint, input 512). Right: our pipeline
    ($256^2$ crops; DDColor input 256), FID and LPIPS. Final: FD + distilled autoguidance, $w=2$.}
  \label{tab:supp:coco}
  \centering\footnotesize
  \setlength{\tabcolsep}{2.5pt}
  \begin{tabular}{@{}lcccc|cc@{}}
    \toprule
    & \multicolumn{4}{c|}{DDColor's protocol} & \multicolumn{2}{c}{ours} \\
    method & FID & CF & $\Delta$CF & PSNR & FID & LPIPS \\
    \midrule
    CIC~\cite{zhang2016colorful} & 27.88 & 33.84 & 4.40 & 22.73 & & \\
    InstColor~\cite{su2020instance} & 13.09 & 27.45 & 10.79 & 23.38 & & \\
    DeOldify & 13.86 & 24.99 & 13.25 & 24.19 & & \\
    ColTran~\cite{kumar2021coltran} & 14.94 & 36.27 & 1.97 & 21.72 & & \\
    ColorFormer~\cite{ji2022colorformer} & 8.68 & 36.34 & 1.90 & 23.91 & & \\
    DDColor-tiny & 7.24 & 38.48 & 0.24 & 23.45 & & \\
    DDColor-large & 5.18 & 38.48 & 0.24 & 22.85 & & \\
    \midrule
    DDColor-large, released & \textbf{4.10} & 40.53 & 2.29 & 23.30 & \textbf{6.60} & \textbf{0.135} \\
    \method-B & 4.99 & 28.98 & 9.26 & 22.43 & 8.76 & 0.162 \\
    \method-B+D & 4.48 & 29.64 & 8.60 & 23.07 & 7.56 & 0.145 \\
    \quad + FD & 4.28 & 28.78 & 9.46 & 23.69 & 7.28 & 0.136 \\
    \quad final & 4.29 & 34.96 & 3.28 & 23.10 & 7.25 & 0.146 \\
    \bottomrule
  \end{tabular}
\end{table}

\paragraph{Prokudin-Gorsky.}
\label{sec:supp:prokudin}

\begin{figure*}[t]
  \centering
  \includegraphics[width=0.75\linewidth]{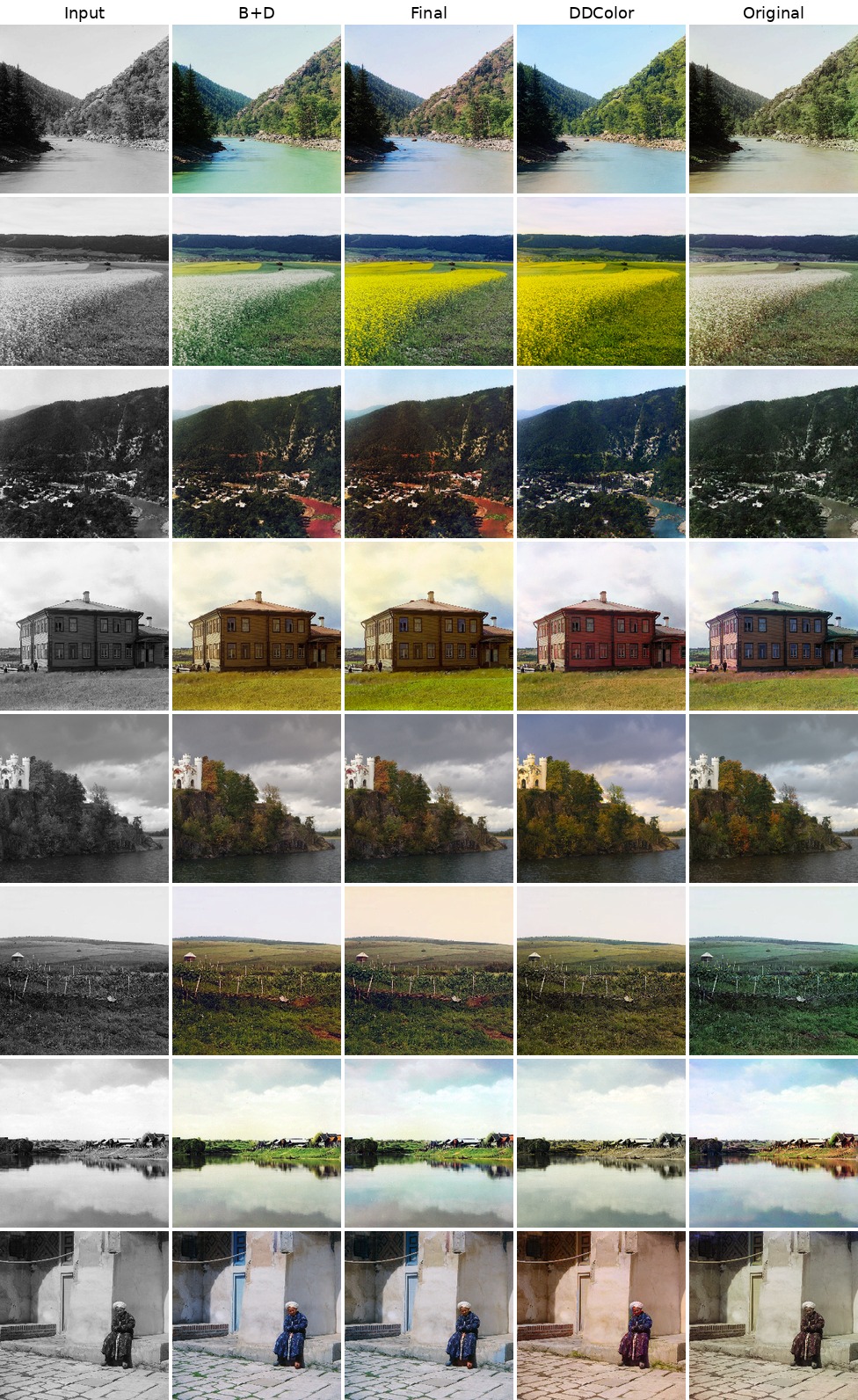}
  \caption{\textbf{Prokudin-Gorsky photographs} (random draw, seed 1, $\omega=2$). DDColor turns
    meadows yellow and saturates surfaces (the house); our final model stays closer to the muted
    palette of the originals.}
  \label{fig:supp:prokudin}
\end{figure*}

To test outside ImageNet we use the Prokudin-Gorsky collection: 1818 restored color photographs
taken in 1905--1915 with the three-exposure method (landscapes, architecture, some portraits and
interiors). They are prepared like val5k (center square, linear resize to 256) and colorized without
fine-tuning or selection, DDColor through the same pipeline as on val5k (\cref{tab:supp:prokudin},
\cref{fig:supp:prokudin}). Every one-step model of ours has a lower FID than DDColor; a paired bootstrap
over images (1000 resamples) puts all differences below zero (final model $-1.95$, 95\% interval
$-2.73$ to $-1.22$). The best FID belongs to B, without pretrained features, so the gain does not come
from the DINOv3 input. DDColor's prior of warm, saturated colors does not fit this collection: its
CF is 36.7 against 31.0, and it turns vegetation yellow (share of green hues 0.07 against 0.17 in the
originals, yellow 0.52 against 0.42). Our final model matches the originals' saturation and green
share; FD post-training gives the best LPIPS, PSNR and SSIM, while DDColor keeps a slightly better
\dE. This is one collection by one photographer, and its colors are those of the restored scans; FID
on 1818 images is biased upwards but comparable between methods on the same images.

\begin{table}[h]
  \caption{\textbf{Prokudin-Gorsky collection} (1818 images, 1905--1915; $\omega=2$, seeds 1 and 2,
    FID on seed 1, seed noise $\approx0.1$). Ground-truth CF 31.0. Final: FD + distilled
    autoguidance, $w=2$.}
  \label{tab:supp:prokudin}
  \centering\footnotesize
  \setlength{\tabcolsep}{3pt}
  \begin{tabular}{@{}lccccccc@{}}
    \toprule
    & FID & LPIPS & \dE & CF & PSNR & SSIM & div. \\
    \midrule
    DDColor & 19.69 & 0.138 & \textbf{10.04} & 36.7 & 23.73 & 0.903 & 0 \\
    \method-B & \textbf{17.34} & 0.146 & 11.02 & 26.9 & 23.76 & 0.924 & 0.111 \\
    \method-B+D & 18.14 & 0.139 & 10.80 & 28.0 & 23.92 & 0.929 & 0.103 \\
    \quad + FD & 17.84 & \textbf{0.133} & 10.10 & 25.7 & \textbf{24.43} & \textbf{0.934} & 0.059 \\
    \quad final & 17.74 & 0.151 & 10.78 & 31.4 & 23.62 & 0.923 & 0.073 \\
    \bottomrule
  \end{tabular}
\end{table}

\section{Real black-and-white photographs}
\label{sec:supp:oldphotos}

Old photographs are the main use of colorization, but none of the compared models is trained for them:
grain, faded contrast and the tone of scanned prints are absent from ImageNet. We therefore analyze
failure modes rather than claim accuracy; there is no ground truth.

\begin{figure*}[t]
  \centering
  \includegraphics[width=0.7\linewidth]{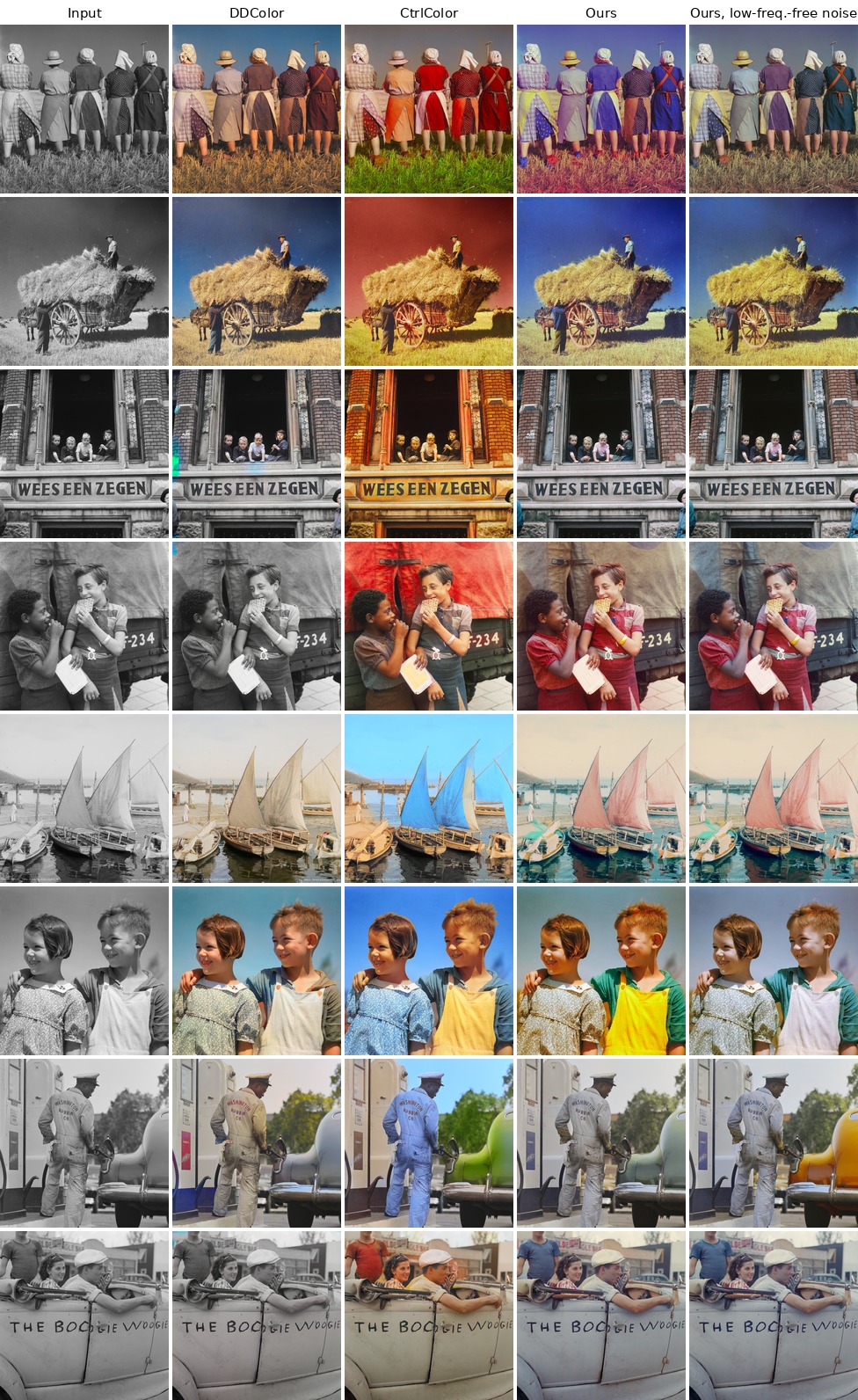}
  \caption{\textbf{Freely licensed archive photographs} (rows 1--4: Nationaal Archief, Anefo, 1945, CC0;
    rows 5--8: Library of Congress, Detroit Publishing Co. and FSA/OWI, 1900--1942, no known restrictions,
    master scans with the film border cropped); center squares of whole-photo outputs. DDColor leaves two
    photographs gray (rows 4 and 8) and adds a cyan blob (row 3); CtrlColor saturates (red sky and wall,
    blue sails and overalls); ours colorizes every photograph but can cast the whole image (row 1), which
    the low-frequency-free noise removes.}
  \label{fig:supp:oldphotos}
\end{figure*}

\begin{figure*}[t]
  \centering
  \includegraphics[width=0.62\linewidth]{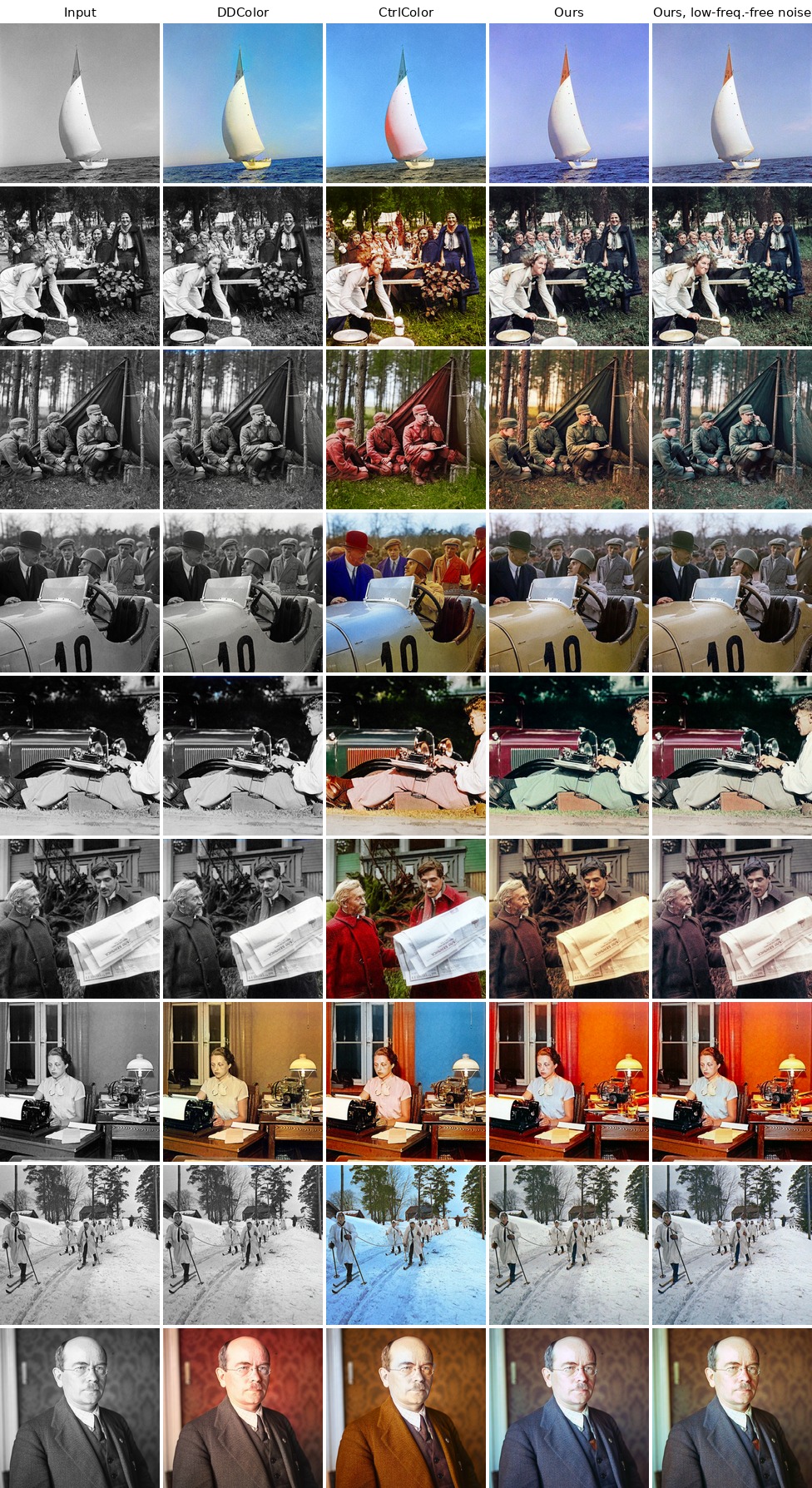}
  \caption{\textbf{Finna-JOKA.} Nine photographs picked by content on sheets of grayscale inputs (four
    random sheets of 48); center squares of whole-photo outputs. DDColor leaves six gray, CtrlColor
    saturates (red coats, blue snow); ours colors all of them, with occasional global casts (purple sky, red
    office) that the low-frequency-free noise softens. Photographs: Finnish Heritage Agency, Journalistic
    Picture Archive JOKA, CC BY 4.0; photographers Hugo Sundstr\"om (rows 1--4 and 8), Neittamo Oy (row 5),
    unknown (rows 6, 7, 9).}
  \label{fig:supp:finna}
\end{figure*}

\paragraph{Data and protocol.} Finna-JOKA: 4594 press photographs up to 1940 from the Journalistic
Picture Archive JOKA, published by the Finnish Heritage Agency under CC BY 4.0 for captioning and
colorization (\texttt{NatLibFi/Finna-JOKA-images}); ColorFLUX evaluates old-photo colorization on 50 of
them~\cite{li2026colorflux}. All of it is used, and nothing was tuned on it: choices such as the noise
filter below were made on separate development photographs. Every method colorizes the whole photograph
at its own input size and its $a^*b^*$ are put on the original lightness (DDColor's pipeline): DDColor at
input 512, CtrlColor in automatic mode at short side 512 (DDIM, 20 steps), our final model with seed 1. We
report colorfulness, mean chroma, the share of outputs left gray (mean chroma below 3) and the share with a
strong global cast ($|\overline{a^*b^*}|>15$) in \cref{tab:supp:oldphotos}; \cref{fig:supp:finna,fig:supp:oldphotos}
show examples.

\begin{table}[h]
  \caption{\textbf{Finna-JOKA} (4594 black-and-white photographs, no ground truth). Gray: share of outputs
    with mean chroma below 3. Cast: share with a global cast $|\overline{a^*b^*}|>15$. Low-freq.-free: the
    64$\times$64 block means removed from the noise.}
  \label{tab:supp:oldphotos}
  \centering\footnotesize
  \setlength{\tabcolsep}{4pt}
  \begin{tabular}{@{}lcccc@{}}
    \toprule
    method & CF & chroma & gray & cast \\
    \midrule
    DDColor & 27.9 & 9.2 & 0.401 & 0.188 \\
    CtrlColor & 53.7 & 22.0 & 0.000 & 0.413 \\
    \method, final & 28.9 & 12.5 & 0.002 & 0.160 \\
    \quad low-freq.-free noise & 25.7 & 10.7 & 0.001 & 0.097 \\
    \bottomrule
  \end{tabular}
\end{table}

\paragraph{DDColor often does not colorize.} It returns an essentially gray image for 40\% of the
photographs, often with a small cyan blob at the top edge (57\% at input 256, its training size; the table
uses 512, the default of its inference script and the more favorable for it). The likely cause is in the training data:
about 3\% of ImageNet photographs are themselves black and white (2.5--3.2\% of val5k, depending
on how the chroma is measured), and DDColor's official training list keeps every image, so ``a gray photograph stays gray'' is a
correct answer for it. On val5k it returns gray for 14\% of the gray-truth images against 0.3\% of colorful
ones. Our training list excludes such images (none among 4000 random draws) and our model returns gray for
7 of the 4594 photographs (0.15\%). The switch is global and fragile: adding film grain to colorful ImageNet images
makes DDColor return gray on 4.7\% of them (none without grain), and on development photographs a thin
black frame around the image brings color back on 5 of 7 gray outputs. We do not alter inputs for any
method. CtrlColor fails the other way: it never leaves a photograph gray but doubles the colorfulness of
the others and casts 41\% of the photographs.

\paragraph{Our failure: global casts drawn by the noise.} Our outputs are sometimes tinted as a whole
(yellow-green, purple, orange). Over 8 seeds, the share of the variance of the global cast that is
between images rather than between seeds is 0.66 on ImageNet but 0.32--0.43 on development old
photographs, and no old photograph is cast with all 8 seeds: on unfamiliar inputs the noise, not the
input, decides the global color. The lightness of the old photographs has the same statistics as
ImageNet's (mean, 1st and 99th percentiles) and normalizing it does not reduce casts. The two channel means
of the noise alone explain 19\% of the seed-to-seed variation of the cast on ImageNet and 37--48\% on
the development photographs.

\paragraph{Low-frequency-free noise.} Subtracting the 64$\times$64 block means from the noise before the
single step (16 values per channel, the noise norm is almost unchanged) samples at the average
low-frequency noise. On Finna-JOKA it lowers strong casts from 16\% to 10\%, partly through lower chroma
(\cref{tab:supp:oldphotos}), and on val5k it does not cost accuracy (\cref{tab:supp:lowfreq}): FID, LPIPS
and \dE improve, about as much as choosing the medoid of four samples, at one evaluation. The price is
diversity, 0.088 to 0.054, since the low frequencies of the noise are what varies the global color
between seeds. Shrinking the whole noise instead (truncation, $\times0.85$) makes every output gray, and
noise correlated with the input lightness saturates every output (mean chroma 74 against 17): the model
needs noise at its training scale, independent of the input. We keep plain noise for every other result in the paper.

\begin{table}[h]
  \caption{\textbf{Low-frequency-free noise on val5k}, final model, seed 1 (LPIPS, \dE, CF: mean of seeds 1
    and 2 where diversity is given). Medoid of 4: the sample with the smallest summed $a^*b^*$ distance to
    the other three. Seed noise of FID $\approx0.07$; ground-truth CF 38.5; b-o-2: best of two samples by LPIPS.}
  \label{tab:supp:lowfreq}
  \centering\footnotesize
  \setlength{\tabcolsep}{3pt}
  \begin{tabular}{@{}lccccccc@{}}
    \toprule
    noise & NFE & FID & LPIPS & \dE & CF & b-o-2 & div. \\
    \midrule
    plain & 1 & 5.14 & 0.150 & 10.33 & 37.2 & 0.132 & 0.088 \\
    $-$ channel means & 1 & 5.10 & 0.143 & 9.89 & 35.6 & & \\
    $-$ 64$^2$ block means & 1 & 5.06 & 0.141 & 9.74 & 35.2 & 0.130 & 0.054 \\
    $-$ 32$^2$ block means & 1 & 5.06 & 0.138 & 9.59 & 33.7 & & \\
    plain, medoid of 4 & 4 & 5.02 & 0.141 & 9.79 & 34.6 & & \\
    \bottomrule
  \end{tabular}
\end{table}

\section{Flow-matching baseline}
\label{sec:supp:fm}

The S model with masked guidance (\cref{tab:supp:scratch}) trained a second time as plain flow
matching: every training row has $r=t$, so there is no JVP, with the same network, losses, guidance,
seed, data order and schedule. It is sampled with an ODE on its velocity (the $u$-head at $r=t$,
Heun's method, the last step Euler) at the same guidance scale input; one step of it is the
conditional mean. At equal $\omega$, the 31-evaluation ODE is 0.14--0.25 FID better than one
mean-flow step for $\omega\ge2$, equal at 1.5 and worse at 1, and paler and less diverse at every
$\omega$ (\cref{tab:supp:fm}); more ODE steps move it towards the mean-flow sample (CF 24.5 to 28.2,
diversity 0.148 to 0.172 from 31 to 127 evaluations at $\omega=2$) at an unchanged FID.
At matched colorfulness and diversity, one mean-flow step at $\omega=3$ (CF 27.5, diversity 0.172)
and the 127-evaluation ODE at $\omega=2$ (CF 28.2, diversity 0.172) are level: FID 10.07 \vs 10.04,
LPIPS 0.198 \vs 0.195, \dE 12.69 \vs 12.45.

\begin{table}[h]
  \caption{\textbf{Mean flow \vs flow matching}, the same S model trained both ways (val5k, first
    sample; diversity over two samples).}
  \label{tab:supp:fm}
  \centering\footnotesize
  \setlength{\tabcolsep}{2.5pt}
  \begin{tabular}{@{}clrccccc@{}}
    \toprule
    $\omega$ & sampler & NFE & FID & LPIPS & \dE & CF & div. \\
    \midrule
    1 & mean flow, one step & 1 & \textbf{10.75} & 0.201 & 13.20 & 33.4 & 0.188 \\
      & FM, Heun & 31 & 11.24 & 0.185 & 12.05 & 26.3 & 0.151 \\
    \midrule
    1.5 & mean flow, one step & 1 & 10.39 & 0.200 & 13.07 & 32.6 & 0.186 \\
      & FM, Heun & 31 & 10.39 & 0.185 & 11.95 & 25.6 & 0.150 \\
    \midrule
    2 & mean flow, one step & 1 & 10.20 & 0.200 & 12.95 & 31.5 & 0.184 \\
      & FM, one step & 1 & 10.80 & 0.167 & 10.25 & 17.0 & 0.059 \\
      & FM, Heun & 31 & \textbf{9.95} & 0.186 & 11.87 & 24.5 & 0.148 \\
      & FM, Heun & 63 & 10.00 & 0.192 & 12.26 & 26.9 & 0.164 \\
      & FM, Heun & 127 & 10.04 & 0.195 & 12.45 & 28.2 & 0.172 \\
    \midrule
    3 & mean flow, one step & 1 & 10.07 & 0.198 & 12.69 & 27.5 & 0.172 \\
      & FM, Heun & 31 & \textbf{9.93} & 0.187 & 11.78 & 21.2 & 0.137 \\
    \bottomrule
  \end{tabular}
\end{table}

\section{Deterministic regressor}
\label{sec:supp:regressor}

The S model trained as a deterministic regressor, twice (the seeds and data orders of the two mean-flow
runs): the same network, losses (perceptual, edge) and schedule, but with zero noise and the time pair fixed at
$r=0$, $t=1$, so there is no JVP and the perceptual losses apply to every example; it has no
guidance. Neither model sees Inception or DINOv3 during training (the perceptual losses use VGG
and ConvNeXt-V2), so besides Inception FID and FD$_\text{CLIP}$ we report the Fr\'echet distance in
DINOv3 ViT-B/16 features and a saturation-matched FID, in which each output's $a^*b^*$ is scaled so
that its colorfulness equals that of the ground truth (a diagnostic, as it uses the ground truth).

\Cref{tab:supp:regressor} shows that the two are level in set metrics, but the metrics disagree on
the order. Averaged over the two training runs, Inception and CLIP favor the regressor by 0.25 FID
(9.86 \vs 10.11; the runs of one model differ by 0.15--0.19) and 0.76 FD$_\text{CLIP}$ (9.57 \vs
10.33); DINOv3 favors the mean flow by 0.64 (9.16 \vs 8.52, 7\%), more than the spread between runs
(0.29 for the regressor, 0.02 for the mean flow). The regressor's lead in Inception space is
not its paler output: with colorfulness matched to the ground truth it stays 0.5--0.7 ahead (9.40
and 9.23 \vs 9.91). Its LPIPS
and \dE are much lower, as expected of a single averaged answer. The mean flow is more colorful
(CF 31.5 \vs 27.0; ground truth 38.5) and gives a different colorization per noise at the same
inference cost; without guidance it trails the regressor in Inception and CLIP space and is level in DINOv3
(9.26 \vs 9.01--9.31).

\begin{table}[h]
  \caption{\textbf{Deterministic regressor \vs mean flow}, the same S network, losses and schedule
    (val5k, first sample). MF: mean flow with masked guidance; seed 43: second training run of each.}
  \label{tab:supp:regressor}
  \centering\footnotesize
  \setlength{\tabcolsep}{3pt}
  \begin{tabular}{@{}lcccccc@{}}
    \toprule
    model & FID & FD$_\text{CLIP}$ & FD$_\text{D}$ & LPIPS & \dE & CF / div. \\
    \midrule
    regressor & 9.93 & 9.83 & 9.01 & \textbf{0.150} & \textbf{9.66} & 27.0 / 0 \\
    \quad seed 43 & \textbf{9.79} & \textbf{9.32} & 9.31 & \textbf{0.150} & 9.71 & 26.8 / 0 \\
    MF, $\omega=2$ & 10.20 & 10.45 & 8.52 & 0.200 & 12.95 & 31.5 / 0.184 \\
    \quad seed 43 & 10.01 & 10.21 & 8.53 & 0.199 & 12.89 & 30.3 / 0.180 \\
    MF, $\omega=3$ & 10.07 & 11.28 & \textbf{8.46} & 0.198 & 12.69 & 27.5 / 0.172 \\
    MF, no guidance & 10.74 & 10.28 & 9.26 & 0.194 & 12.80 & 30.6 / 0.172 \\
    \bottomrule
  \end{tabular}
\end{table}

\section{Negative results}
\label{sec:supp:negative}

Changes that did not help, all with numbers above or in the main text: few-step sampling with the
average velocity; guidance against an empty condition; inference-time guidance with an untrained
mask, blur or untrained weak model; time sampling shifted to high noise; representation alignment
on a converged model; a non-learned DINOv3 verifier; diversity anchors for FD post-training; a
larger batch after epoch 30; post-hoc scaling of chroma (FID 8.74 to 8.86 at $\times1.3$); a
larger generator with a fixed ViT-B encoder.

\section{Galleries}
\label{sec:supp:gallery}

\begin{figure*}[t]
  \centering
  \includegraphics[width=\linewidth]{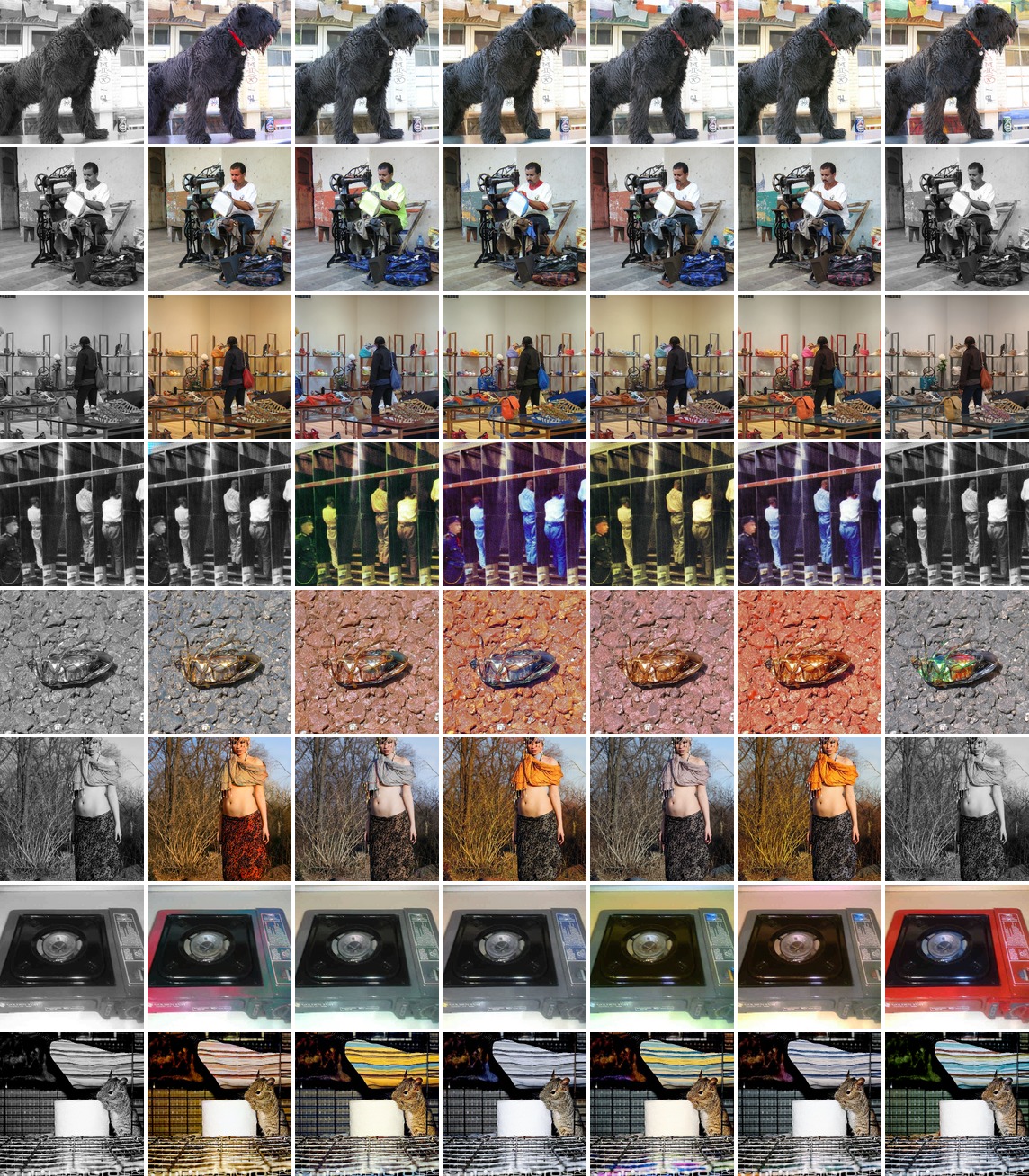}
  \makebox[\linewidth]{\scriptsize
    \makebox[0.1428\linewidth]{Input}\makebox[0.1428\linewidth]{DDColor}%
    \makebox[0.1428\linewidth]{Ours-B, \#1}\makebox[0.1428\linewidth]{Ours-B, \#2}%
    \makebox[0.1428\linewidth]{Ours-B+D, \#1}\makebox[0.1428\linewidth]{Ours-B+D, \#2}%
    \makebox[0.1428\linewidth]{Ground truth}}
  \caption{\textbf{Random images} (fixed seed, all of val5k, no selection), $\omega=2$.}
  \label{fig:supp:random}
\end{figure*}

The teaser of the main text shows selected examples. Its left rows were picked by hand among the
173 of the 2500 val5k images with at least median ground-truth colorfulness that pass a rule: the
$a^*b^*$ difference between two samples is in the top 10\% by its local part, and the global shift is
under 30\% of the difference. Its right rows were picked by hand among 195 photographs drawn at random
from the 4594 of Finna-JOKA (Finnish Heritage Agency, Journalistic Picture Archive JOKA, CC BY 4.0;
photographers Bror Brandt for the first row and Hugo Sundstr\"om for the others, the last attribution
uncertain), two on which DDColor's output is gray and two on which it is not.
\Cref{fig:supp:random} is an unselected grid.

All images below are selected by fixed rules on the per-image metrics of val5k (guidance
$\omega=2$, LPIPS of the first sample), never by hand.
\emph{Best}: lowest LPIPS among images whose ground truth is at least median colorful (otherwise
nearly gray photographs dominate).
\emph{Worst}: highest LPIPS over all images.
\emph{Wins} and \emph{losses}: largest negative and positive difference LPIPS(ours) $-$
LPIPS(DDColor) among images whose ground truth is at least median colorful.
Columns: input, DDColor~\cite{kang2023ddcolor}, two samples of ours, ground truth.

\newcommand{\gallery}[3]{%
\begin{figure}[t]
  \centering
  \includegraphics[width=\linewidth]{figures/supp_#1.jpg}
  \makebox[\linewidth]{\scriptsize\makebox[0.2\linewidth]{Input}\makebox[0.2\linewidth]{DDColor}%
    \makebox[0.2\linewidth]{Ours \#1}\makebox[0.2\linewidth]{Ours \#2}\makebox[0.2\linewidth]{GT}}
  \caption{#2}
  \label{fig:supp:#1}
\end{figure}}

\gallery{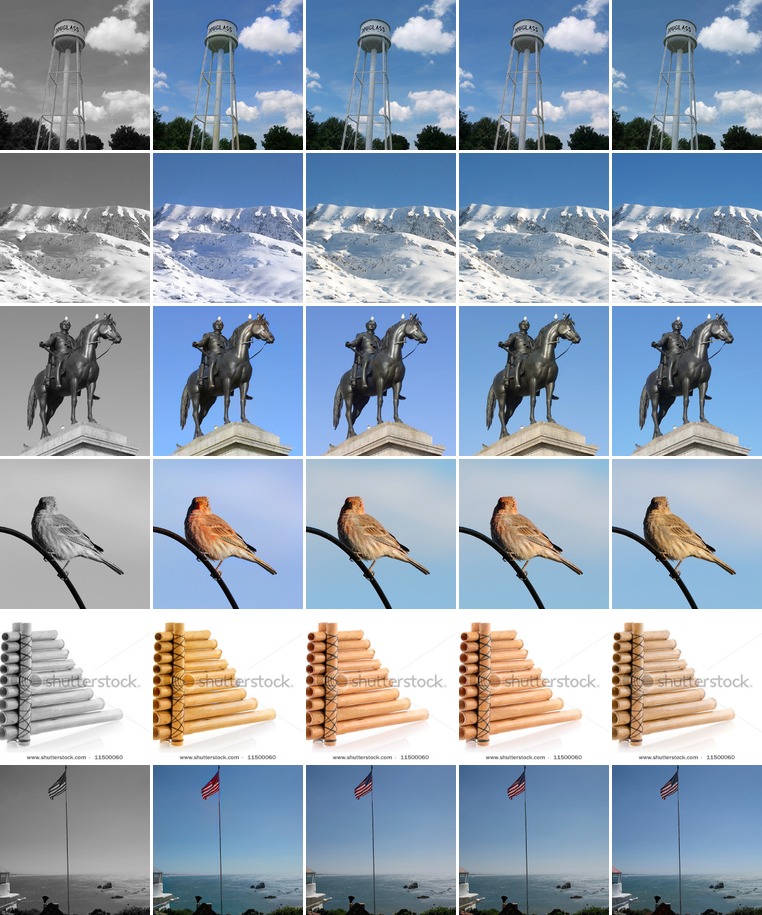}{\textbf{\method-B+D, best.} Skies, snow and other low-ambiguity scenes; the two
  samples barely differ.}{}
\gallery{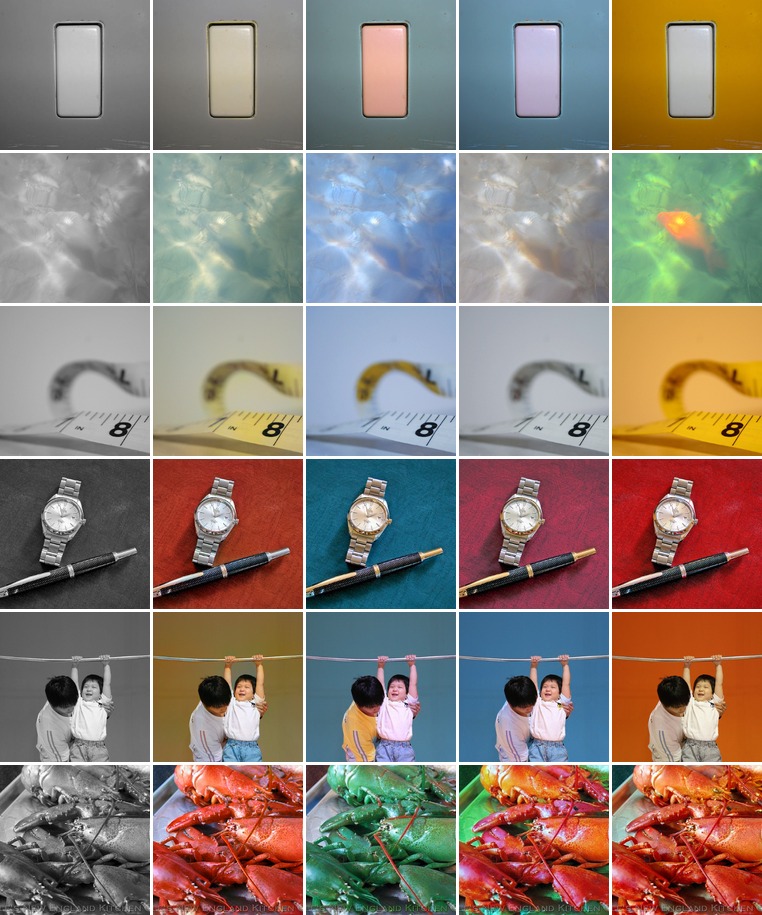}{\textbf{\method-B+D, worst.} Mostly genuinely ambiguous objects (the background
  of a product shot, a measuring tape, a pepper): our samples are plausible but differ from the
  ground truth, and LPIPS penalizes any departure.}{}
\gallery{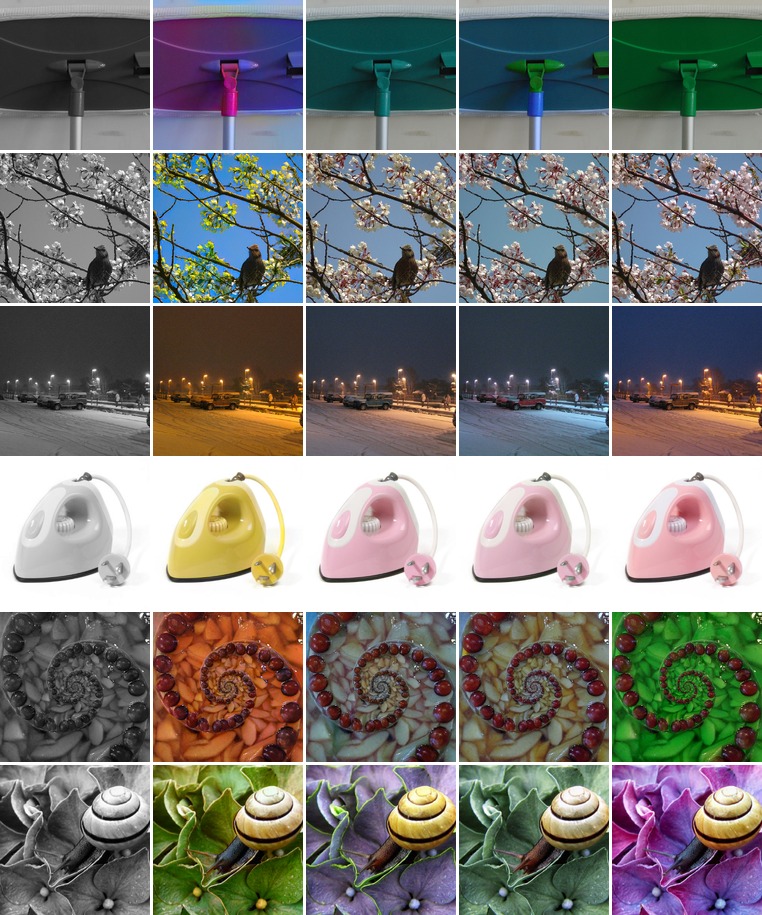}{\textbf{\method-B+D, largest wins over DDColor.} DDColor's saturated colors
  (purple sky, orange night scene, yellow iron) against a ground truth that is muted.}{}
\gallery{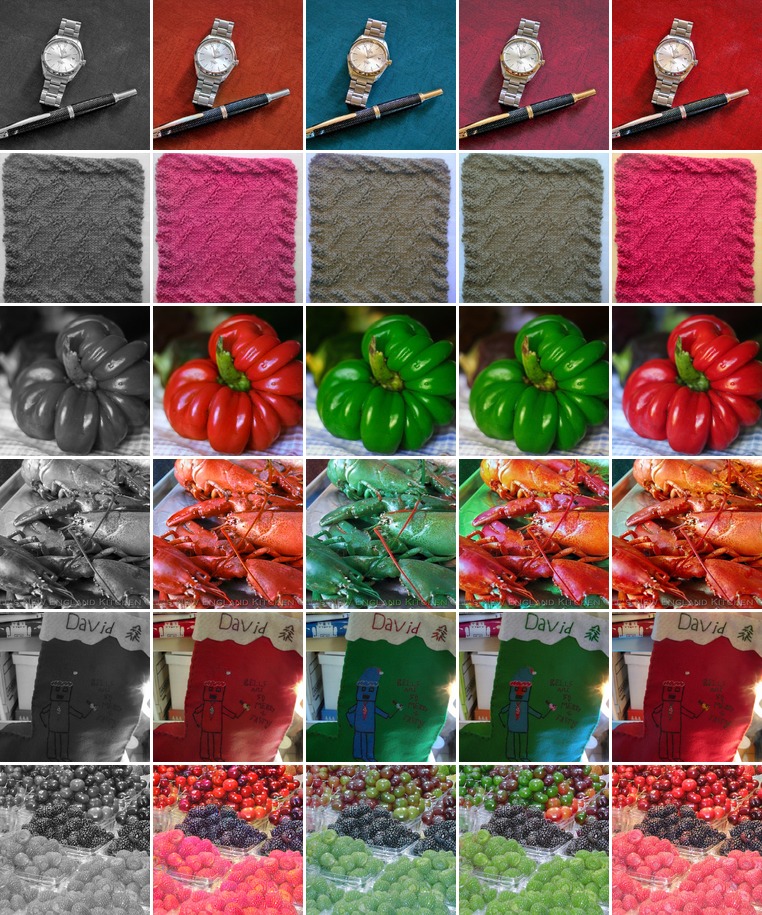}{\textbf{\method-B+D, largest losses to DDColor.} Typical semantic failures:
  red objects (pepper, lobster, berries, cloth) colored green or left gray.}{}
\gallery{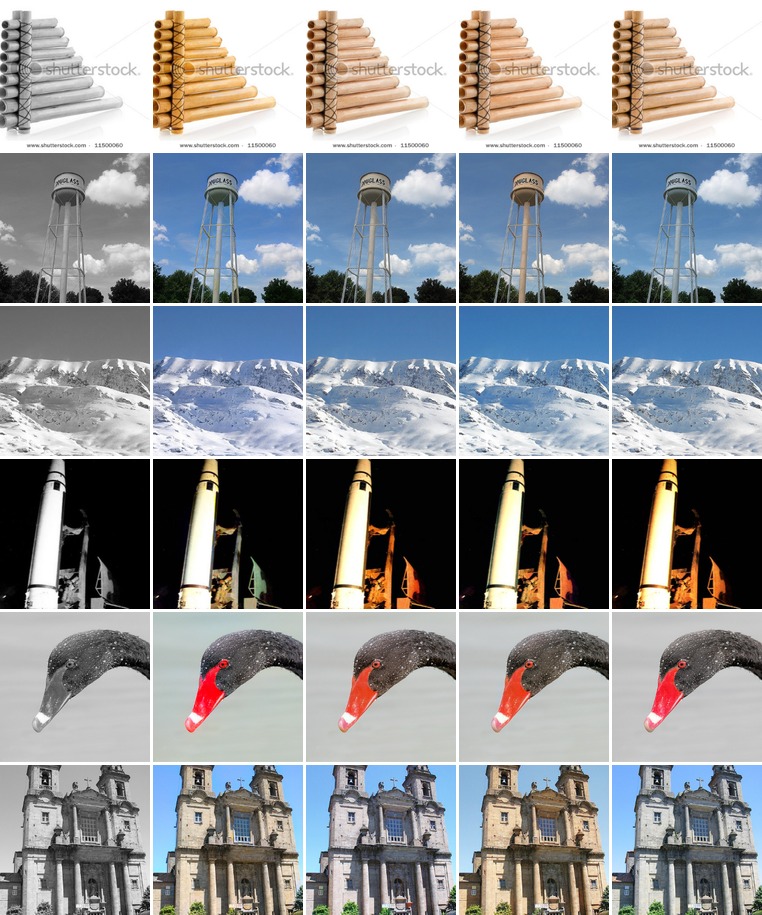}{\textbf{\method-B (no pretrained features), best.}}{}
\gallery{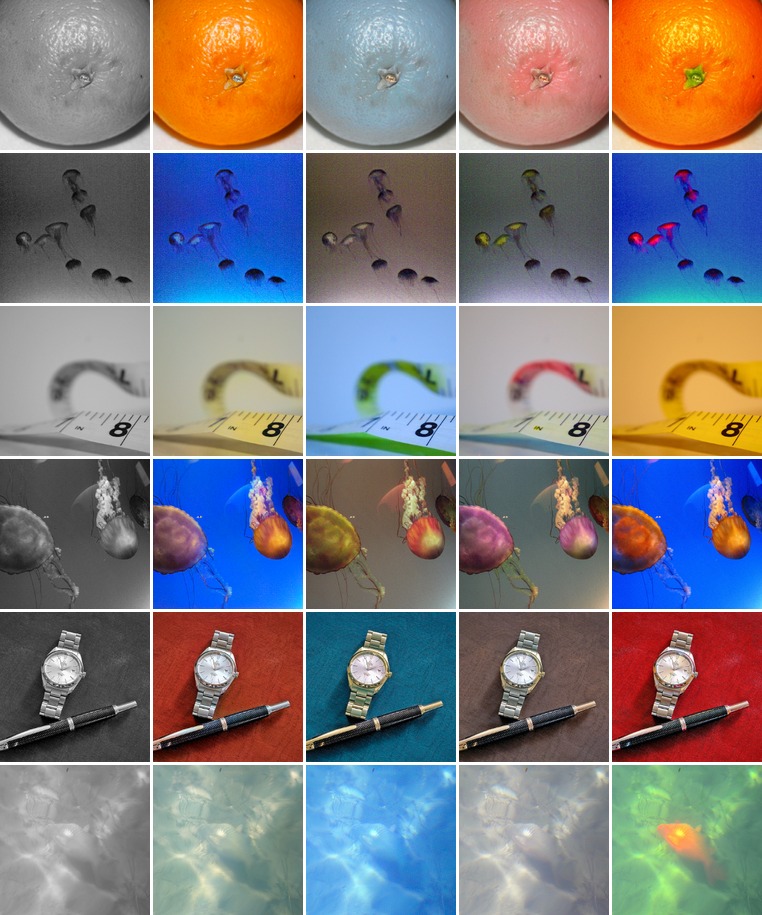}{\textbf{\method-B (no pretrained features), worst.}}{}

\end{document}